\documentclass[10pt,twocolumn,letterpaper]{article}

\usepackage[pagenumbers]{cvpr} 

\newcommand{\paragrapht}[1]{\noindent\textbf{#1}}

\usepackage{xspace}
\newcommand{\method}{LoP3R\xspace}

\usepackage{lipsum}

\usepackage{multirow}

\usepackage{colortbl}
\RequirePackage{booktabs}
\usepackage{lipsum}

\usepackage{multirow}

\usepackage{amsmath, amssymb, amsfonts} 
\usepackage{graphicx} 
\usepackage{bm} 
\usepackage{bbm}

\usepackage{caption}    
\usepackage{xcolor}
\usepackage{xspace}
\usepackage[accsupp]{axessibility}
\usepackage{wrapfig}
\usepackage{pifont}
\newcommand{\cmark}{\ding{51}}  
\newcommand{\xmark}{\ding{55}} 
\definecolor{dark_green}{rgb}{0, 0.5, 0}
\definecolor{light_purple}{rgb}{0.6, 0.5, 0.8}

\usepackage{xcolor}

\usepackage{algorithm}
\usepackage{algpseudocode}

\usepackage{etoc}      
\usepackage{lineno}   

\usepackage[most]{tcolorbox}
\definecolor{kblue}{RGB}{0,66,148}

\newcounter{findingcounter}

\usepackage{array}
\newcolumntype{C}[1]{>{\centering\arraybackslash}p{#1}}

\definecolor{cvprblue}{rgb}{0.21,0.49,0.74}
\usepackage[pagebackref,breaklinks,colorlinks,allcolors=cvprblue]{hyperref}

\def\confName{CVPR}
\def\confYear{2027}

\title{LoP3R: Long Sequence Panoramic 3D Reconstruction}

\author{
Mungyeom Kim$^{1,*}$ \quad
Jahyeok Koo$^{1,*}$ \quad
Jongmin Lee$^{1,\ddagger}$ \quad
Honggyu An$^{1,\ddagger}$ \quad
Minkyeong Jeon$^{1}$ \\
Jaeyeong Kim$^{1}$ \quad
Wonjun Seong$^{2}$ \quad
Hyeongbok Kim$^{2}$ \quad
Seungryong Kim$^{1,\dagger}$ \\[0.5em]
$^{1}$KAIST AI \qquad $^{2}$AIWORKX \\[0.3em]
Project page: \texttt{\textcolor{purple}{https://cvlab-kaist.github.io/LoP3R/}}
}

\begin{document}

\twocolumn[{%
\renewcommand\twocolumn[1][]{#1}%
\maketitle
\begin{center}
    \includegraphics[width=\linewidth]{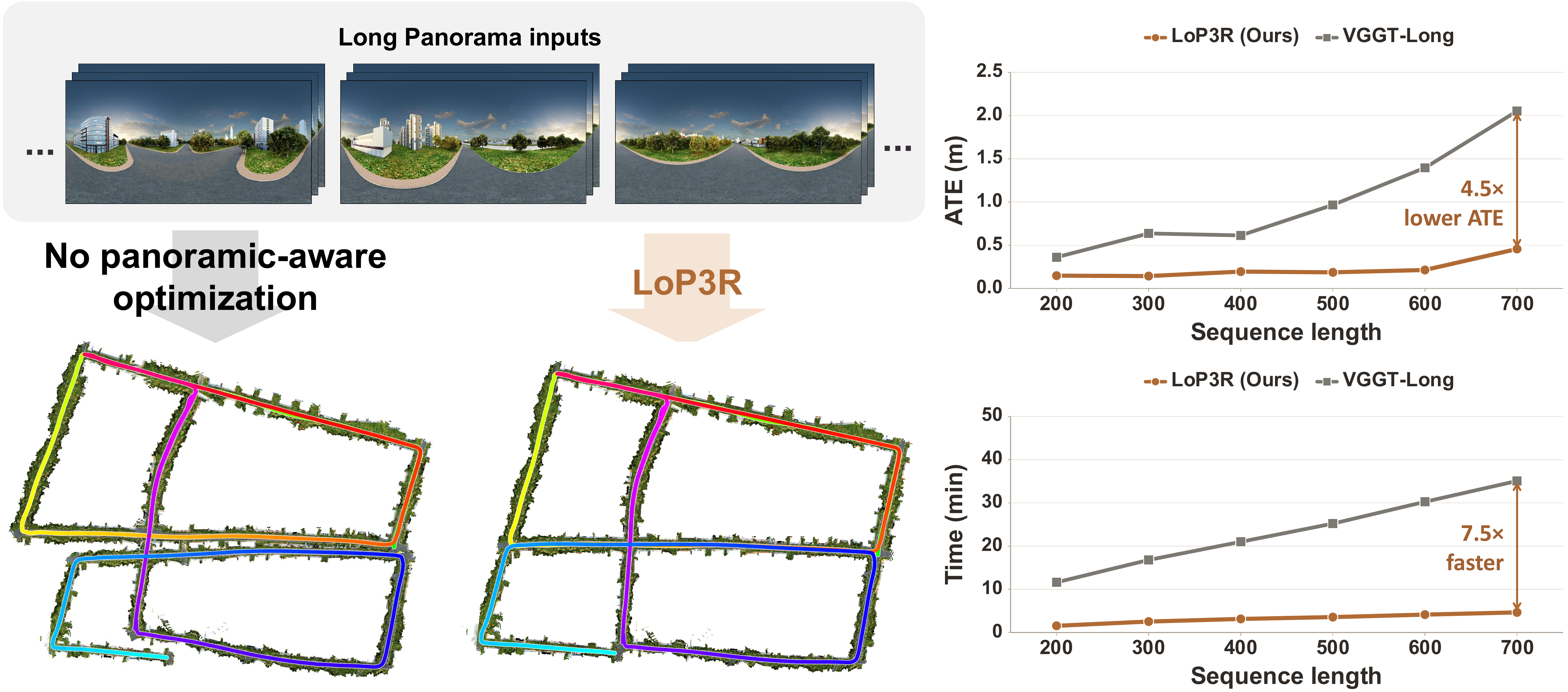}
    \vspace{-15pt}
    \captionof{figure}{We present \textbf{\method}, a training-free pipeline for 3D reconstruction from long panoramic sequences. \textbf{Left:} By incorporating the panoramic structure into pose graph optimization, \method produces a globally consistent reconstruction, whereas the reconstruction without panorama-aware optimization suffers from accumulated drift. \textbf{Right:} Compared with VGGT-Long~\citep{deng2026vggt}, \method achieves lower ATE and faster runtime, with both gaps widening as the sequence grows.}
    \label{fig:Teaser}
\end{center}

\vspace{1em}
}]

\begingroup
  \renewcommand{\thefootnote}{\fnsymbol{footnote}}
  \footnotetext[1]{Co-first authors.}
  \footnotetext[3]{Co-second authors.}
  \footnotetext[2]{Corresponding author.}
\endgroup

\begin{abstract}
Panoramic cameras capture the full $360^\circ$ surroundings in a single shot, allowing large environments to be scanned efficiently as long panoramic sequences. 
Existing methods reconstruct such sequences by projecting each panorama into perspective views and processing them in short chunks with feed-forward geometry transformers. 
However, they either ignore the fact that views from the same panorama share an optical center and have fixed relative rotations, or exploit it only before optimization, leaving the poses within each chunk unrefined.
We propose \method, which incorporates this panoramic structure into global optimization. Its panoramic pose graph represents each panorama as a single node from which the perspective view poses are derived through fixed rotations, so that the structure holds by construction, while the per-view motion estimates serve as edges that jointly refine camera motion. 
Experiments on multiple benchmarks show that \method achieves state-of-the-art accuracy with high computational efficiency and consistent gains across reconstruction backbones.
\end{abstract}


\section{Introduction}
\label{sec:intro}
Reconstructing 3D environments from multi-view images supports applications including digital twins~\citep{pan2023aria, tancik2022block}, autonomous driving~\citep{geiger2013vision, liao2022kitti}, and robotics~\citep{kim2026serf, han2026geometric}.
Traditional methods such as SfM~\citep{schonberger2016structure, pan2024global} and SLAM~\citep{davison2007monoslam, teed2021droid} estimate camera poses and 3D structure through image correspondences and iterative optimization.
Feed-forward approaches~\citep{wang2024dust3r, wang2025vggt, wang2026pi, lin2025depth, wang2026vggtomega} have emerged as an alternative, predicting camera poses and dense geometry from multiple images in a single forward pass.

Recently, panoramic cameras have emerged as an efficient alternative to perspective cameras for capturing large environments, particularly in robotics~\citep{yang2026learning} and construction sites~\citep{centanni2026hilti}.
Since a single shot covers the full $360^\circ$ field of view, a scene can be recorded from far fewer viewpoints.
This has motivated a growing body of work that extends tasks such as mapping~\citep{kim2023calibrating}, visual localization~\citep{kim2024fully}, and 3D visual grounding~\citep{jung2026panogrounder} to panoramic images.

Adapting these feed-forward approaches to panoramas, however, is not straightforward, since the spherical distortion of panoramas prevents the direct use of models trained on perspective images.
Existing approaches therefore either train panorama-specific models~\citep{guo2026panovggt, li2026argus}, whose generalization is limited by scarce panoramic training data, or extract multiple perspective views from each panorama to leverage pretrained perspective models~\citep{song2025pano3r}.
Yet neither scales to the long panoramic sequences required for large environments such as buildings or city blocks, since panorama-specific models are designed for only a few input panoramas and the views extracted from each panorama quickly exceed the input capacity of feed-forward models.

A natural remedy is to split the long sequence into short chunks that fit into the input capacity of feed-forward models, as adopted in long-sequence perspective reconstruction~\citep{deng2026vggt, maggio2026vggt}.
Such pipelines reconstruct each chunk independently, align consecutive chunks through their overlapping frames, and optimize the resulting trajectory.
RIGOR~\citep{huang2026rigor} extends this strategy to panoramas by extracting perspective views from each panorama as input to the geometry transformer.
It further leverages the panoramic structure, \ie, the shared optical center and fixed relative rotations of views from the same panorama, to repair erroneous view predictions within each chunk.
However, this structure serves only to prepare the inputs of its pose graph, rather than as a constraint in the optimization itself.
Moreover, its pose graph optimizes a single transformation per chunk, leaving pose errors within each chunk uncorrected.

Motivated by these limitations, we introduce \textbf{\method} (\textbf{Lo}ng sequence \textbf{P}anoramic \textbf{3}D \textbf{R}econstruction), a chunk-based pipeline for long panoramic sequences that exploits the panoramic structure not only in the chunk predictions but also throughout the camera trajectory optimization.
At its core is a \textit{panoramic pose graph}, which represents each panorama as a single camera node and connects nodes with edges derived from the relative poses of their perspective views.
By optimizing per-panorama poses rather than chunk-level transformations, the graph jointly refines the camera trajectory within and across chunks.
In addition, we propose \textit{panoramic loop detection}, which identifies revisits by adaptively adjusting the similarity threshold to the number of similar perspective views, recovering loops missed by fixed criteria based on a single view pair or all views.

Experiments on multiple benchmarks demonstrate that \method achieves state-of-the-art accuracy on long panoramic sequences while being more efficient than prior chunk-based methods.
We further show that these gains are consistent across different geometry transformers, indicating that \method is not tied to a specific backbone.
Extensive ablation studies and analyses validate the effectiveness of our panorama-specific designs, including the panoramic pose graph and panoramic loop detection.

\section{Related Work}
\label{sec:related}

\paragrapht{Feed-forward 3D reconstruction.}
Multi-view 3D reconstruction has long been addressed by SfM and SLAM pipelines~\citep{schonberger2016structure,pan2024global,mur2015orb}, which rely on correspondence search and iterative optimization. Recently, feed-forward methods have emerged as an alternative: DUSt3R~\citep{wang2024dust3r} directly regresses dense point maps from image pairs without known cameras, and its follow-up works extend it to more accurate matching~\citep{leroy2024grounding}, dynamic scenes~\citep{zhang2025monst3r}, and multi-view inputs~\citep{cabon2025must3r}.
VGGT~\citep{wang2025vggt} further predicts camera parameters, depth maps, point maps, and tracks from many views in a single forward pass, and subsequent models explore depth-and-ray prediction in DA3~\citep{lin2025depth}, reference-free permutation-equivariant reconstruction in $\pi^3$~\citep{wang2026pi}, and scaled model capacity and training data in VGGT-$\Omega$~\citep{wang2026vggtomega}.
We employ these pretrained feed-forward models without fine-tuning to recover consistent geometry and camera trajectories from long panoramic sequences.

\paragrapht{Panoramic 3D reconstruction.}
Earlier approaches to panoramic 3D reconstruction estimated camera poses, depth maps, or point clouds through feature matching~\citep{pagani2011structure, sumikura2019openvslam}, photometric optimization~\citep{huang2022360vo}, or self-supervised learning~\citep{tu2024panopose}.
The emergence of feed-forward geometry transformers~\citep{wang2024dust3r, wang2025vggt} has motivated efforts to utilize these models on panoramic inputs.
These approaches follow two main strategies, either training panorama-specific models that directly encode panoramic images~\citep{guo2026panovggt,li2026argus,ji2026casamaestro,ren2025panosplatt3r} or converting panoramas into multiple perspective views and reconstructing the scene with pretrained perspective models~\citep{song2025pano3r,yuan2026vggt}. 
Our work follows the latter strategy and extends it to long panoramic sequences by imposing the panoramic structure in the global optimization.

\begin{figure*}[t]
    \centering
    \includegraphics[width=\linewidth]{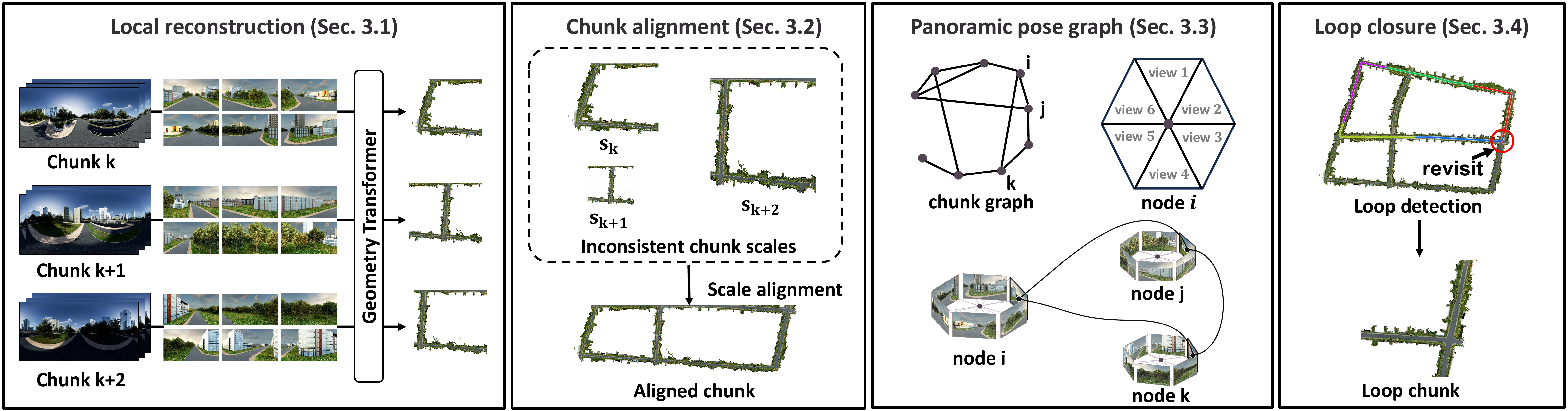}
    \vspace{-15pt}
        \caption{\textbf{Overall pipeline of \method.} Given a long sequence of panoramic images, we extract $V$ perspective views from each panorama and predict the camera poses and depth maps of each chunk independently. The chunks are then aligned to a common scale based on their predicted depths. Finally, the aligned poses are optimized over the panoramic pose graph, together with panoramic loops that exploit revisits to previously observed locations.}
    \label{fig:pipeline}
    \vspace{-18pt}
\end{figure*}

\paragrapht{Long-sequence 3D reconstruction.}
Multi-view feed-forward models process all views jointly through global attention, whose cost grows quadratically with the number of views, and several lines of work extend them to long sequences.
Streaming models instead process the views sequentially with a learned memory, such as a spatial memory~\citep{wang20253d}, a recurrent state~\citep{wang2025continuous}, or a pruned spatio-temporal memory~\citep{chen2025long3r}, but compressing past observations into a bounded memory lets errors accumulate over long trajectories.
Following learned SLAM~\citep{teed2021droid}, other systems build tracking, mapping, and loop closure on top of feed-forward predictions~\citep{liu2025slam3r,murai2025mast3r,maggio2026vggt}.
Training-free chunk-based pipelines reconstruct overlapping chunks independently and align them globally: VGGT-Long~\citep{deng2026vggt} scales this strategy to kilometer-scale perspective sequences, and the concurrent work RIGOR~\citep{huang2026rigor} adapts it to panoramas.
We follow this paradigm, but revisit how the chunks are combined, aligning their scales from depth, and optimizing per-panorama camera poses with per-view relative-pose constraints.

\section{Method}
\label{sec:method}
Given a long sequence of $N$ panoramic images $\mathcal E = \{\textbf{E}_i\}_{i=1}^{N}$, our goal is to reconstruct the 3D environment by estimating the camera pose of each panoramic image, along with its dense depth map, excluding the polar regions (\ie, ceiling and floor).
To this end, we propose our training-free pipeline, \textbf{\method}.

\method first projects each panorama into perspective views, splits the sequence into partially overlapping chunks of consecutive timesteps, and reconstructs each chunk independently with a pretrained feed-forward geometry transformer (Sec.~\ref{sec:local_recon}).
Since each chunk is reconstructed in its own coordinate frame and at an arbitrary scale, we first align the chunk scales using the predicted depths of their shared images (Sec.~\ref{sec:scale}), and then chain the chunks into a global trajectory.
We then refine the resulting trajectory through panoramic pose graph optimization, which preserves the shared optical center and known relative rotations among the perspective views of each panorama (Sec.~\ref{sec:pose_graph}).
To further improve global consistency, we detect loop closures between temporally distant panoramas that revisit the same location and add them to the pose graph as additional constraints (Sec.~\ref{sec:loop}).
The overall pipeline is illustrated in Fig.~\ref{fig:pipeline}.

\subsection{Local reconstruction}
\label{sec:local_recon}
We first reconstruct short temporal windows of the sequence, each in its own local coordinate frame, by estimating camera poses and depth maps with a pretrained feed-forward geometry transformer~\citep{wang2026pi, lin2025depth, wang2026vggtomega}.

\paragrapht{Perspective projection.}
Since the feed-forward geometry transformer takes perspective images as input, we project each panorama $\textbf{E}_i$ into $V$ perspective images $\{I_{i,v}\}_{v=0}^{V-1}$:
\begin{equation}
  I_{i,v} = \Pi(E_i;\, Q_v),
  \label{eq:proj}
\end{equation}
where $\Pi(\cdot)$ denotes the equirectangular-to-perspective projection, and $Q_v \in \mathrm{SO}(3)$ is the fixed rotation mapping coordinates from the panoramic camera frame to the camera frame of perspective view $v$, given by a yaw rotation of $2\pi v/V$ about the vertical axis.
We set the horizontal field of view of each view larger than $360^\circ/V$ so that adjacent views overlap.

\paragrapht{Chunk-wise construction.}
The projected perspective views are then fed to the feed-forward geometry transformer, but processing all $N \times V$ images of the long sequence at once is computationally prohibitive and exceeds its memory.
We therefore adopt a chunk-based approach~\citep{deng2026vggt, huang2026rigor} and group the images into temporally overlapping chunks, which constitute the short temporal windows mentioned above.
Each chunk spans $M$ consecutive timesteps and thus contains $MV$ perspective images, with adjacent chunks sharing $M/2$ timesteps.
For each chunk $k$, the geometry transformer takes its perspective image set $\mathcal{I}_k$ as input and predicts initial camera poses and depth maps.

\paragrapht{Panoramic pose composition.}
At each timestep, the $V$ perspective images are derived from the same panoramic image and therefore the images must share a camera center and have fixed relative rotations $Q_v$. 
Yet, the geometry transformer is unaware of this panoramic structure, so its predicted poses are not guaranteed to satisfy these constraints.
To enforce this structure, we compute a common panoramic pose at each timestep from the $V$ predicted poses.
Specifically, we map each predicted perspective rotation back to the panoramic camera frame using the fixed rotation $Q_v^\top$, and average the resulting $V$ rotations to obtain the common panoramic rotation $\hat R_i^k$.
We then compute the common panoramic translation $\hat t_i^k$ from the median of the $V$ predicted camera centers.
The resulting panoramic poses $\{(\hat R_i^k, \hat t_i^k)\}$ serve as the nodes of the panoramic pose graph described in Sec.~\ref{sec:pose_graph}.

\begin{table*}[t]
    \vspace{-5pt}
    \begin{minipage}[t]{\textwidth}
      \centering
      \caption{\textbf{Quantitative comparison on camera accuracy.} We evaluate \method and the baselines on the Hilti-Trimble-Oxford Dataset (Hilti), PanoCity, and 360Loc benchmarks. \textbf{Bold} and \underline{underline} indicate the best and second-best, respectively.}
      \label{tab:main}
      \resizebox{\linewidth}{!}{
      \begin{tabular}{l|ccc|ccc|ccc}
        \toprule
        \multirow{2}{*}{Method}& \multicolumn{3}{c|}{Hilti~\citep{centanni2026hilti}} & \multicolumn{3}{c|}{PanoCity~\citep{guo2026panovggt}} & \multicolumn{3}{c}{360Loc~\citep{huang2024360loc}} \\
        \cmidrule(lr){2-4} \cmidrule(lr){5-7} \cmidrule(lr){8-10}
         & ATE (m) & RPE$_r$ ($^\circ$) & RPE$_t$ (m)
               & ATE (m) & RPE$_r$ ($^\circ$) & RPE$_t$ (m)
               & ATE (m) & RPE$_r$ ($^\circ$) & RPE$_t$ (m) \\
        \midrule
        MASt3R-SLAM~\citep{murai2025mast3r} & 11.970 & 63.509 & 8.207 & 236.769 & 9.376 & 33.505 & 5.944 & 1.565 & 1.164 \\
        Lingbot-MAP~\citep{chen2026geometric} & 4.375 & 16.036 & 3.347 & 42.751 & 0.772 & 10.460 & 7.243 & 3.228 & 1.505\\
        Scal3R~\citep{lin2026scal3r} & 3.705 & 7.754 & 2.346 & 176.840 & 3.605 & 28.750 & 6.279 & 1.575 & 0.882\\
        \midrule
        $\pi^3$ + VGGT-SLAM 2.0~\citep{maggio2026vggt} & 1.541 & 2.777 & 1.232 & 12.560 & 0.750 & 3.911 & 2.525 & 0.905 & 0.615 \\
        $\pi^3$ + VGGT-Long~\citep{deng2026vggt} & 1.005 & 1.894 & 0.706 & 23.722 & 0.527 & 2.969 & 3.078 & 0.662 & 0.436\\
        $\pi^3$ + RIGOR~\citep{huang2026rigor} & 0.458 & 1.692 & 0.366 & 15.352 & 0.516 & 2.452 & 2.315 & 0.664 & 0.366\\
        \rowcolor{orange!20} $\pi^3$ + \method (Ours) & 0.254 & 1.268 & 0.236 & 12.359 & \underline{0.335} & 2.196 & 0.762 & 0.314 & 0.155 \\
        \midrule
        VGGT-$\Omega$ + VGGT-SLAM 2.0~\citep{maggio2026vggt} & 1.143 & 2.598 & 0.864 & 11.485 & 0.623 & 3.666 & 1.538 & 0.565 & 0.357 \\
        VGGT-$\Omega$ + VGGT-Long~\citep{deng2026vggt} & 0.859 & 1.628 & 0.568 & 18.295 & 0.372 & 1.924 & 1.162 & 0.312 & 0.170 \\
        VGGT-$\Omega$ + RIGOR~\citep{huang2026rigor} & 0.462 & 1.483 & 0.358 & 12.733 & 0.372 & 1.852 & 0.725 & 0.310 & 0.151 \\
        \rowcolor{orange!20} VGGT-$\Omega$ + \method (Ours) & \underline{0.207} & \underline{1.105} & \underline{0.196} & \textbf{5.337} & \textbf{0.190} & \textbf{1.108} & \underline{0.698} & \textbf{0.224} & \underline{0.135} \\
        \midrule
        DA3 + VGGT-SLAM 2.0~\citep{maggio2026vggt} & 2.710 & 3.768 & 2.235 & 170.644 & 3.513 & 20.485 & 6.694 & 2.012 & 2.063\\
        DA3 + VGGT-Long~\citep{deng2026vggt} & 1.012 & 1.763 & 0.703 & 25.959 & 0.951 & 3.179 & 2.244 & 0.707 & 0.314 \\
        DA3 + RIGOR~\citep{huang2026rigor} & 0.323 & 1.384 & 0.271 & 17.658 & 0.930 & 1.911 & 1.634 & 0.767 & 0.246 \\
        \rowcolor{orange!20} DA3 + \method (Ours) & \textbf{0.146} & \textbf{0.957} & \textbf{0.145} & \underline{5.460} & 0.341 & \underline{1.219} & \textbf{0.574} & \underline{0.295} & \textbf{0.133} \\
        \bottomrule
      \end{tabular}
      }
  \end{minipage}

\end{table*}
\subsection{Chunk alignment}
\label{sec:scale}
\paragraph{Scale alignment.}
Since each chunk is reconstructed independently, the predictions of different chunks have inconsistent scales.
We therefore align the chunks to a common scale using the predicted depths of images shared by consecutive chunks.
We assign an unknown scale $s_a$ to each chunk $a$ and fix $s_1 = 1$, using the first chunk as the reference scale.
If an image $I_{i,v}$ appears in two chunks $a$ and $b$, its two predicted depth maps should differ only by the
scale ratio between the chunks, which gives one equation:
\begin{equation}
  \frac{s_a}{s_b} = \operatorname*{median}_{p \in \Omega_{i,v}} \frac{D_{i,v}^{a}(p)}{D_{i,v}^{b}(p)},
  \label{eq:scale_eq}
\end{equation}
where $\Omega_{i,v}$ is the set of pixels with positive depth and confidence above $\gamma$ times the median confidence of the image.
Since adjacent chunks share multiple images, the ratios obtained from different shared images may be inconsistent due to errors in the predicted depths.
We therefore jointly solve for the chunk scales in the log domain by minimizing a Huber loss~\cite{huber1992robust} of the residuals with IRLS~\cite{holland1977robust}.
\paragraph{Pose alignment.}
After aligning all chunks to a common scale, we sequentially transform every chunk into the coordinate frame of the first chunk. For each pair of adjacent chunks, we estimate their relative rigid transformation from their shared timesteps, averaging the rotations and taking the median of the translations obtained from each timestep.

\subsection{Panoramic pose graph}
\label{sec:pose_graph}
We then construct a \textit{panoramic pose graph}, initialized with these transformed poses, to optimize the camera trajectory with the panoramic structure.
Each node represents the camera-to-world pose of the panoramic camera at a timestep, and edges connect nodes within the same chunk.
Specifically, each pair of nodes in a chunk is connected by $V$ edges, each representing their relative pose predicted from one perspective view.
We jointly optimize all nodes using the edges from all chunks.

Formally, we parameterize each node as $X_i = (R_i^\top, -R_i^\top t_i) \in \mathrm{SE}(3)$, where $(R_i, t_i)$ is the world-to-camera pose of the $i$-th panoramic camera.
We initialize each node with the transformed composed panoramic pose $(\hat R_i^k, \hat t_i^k)$, retaining the estimate from the earlier chunk for timesteps shared between adjacent chunks.
The corresponding camera-to-world pose of view $v$ is $X_{i,v} = X_i \bar{Q}_v$, where $\bar{Q}_v = (Q_v^\top, \mathbf{0})$ is the inverse of the projection rotation $Q_v$ in Eq.~\eqref{eq:proj}, written as a rigid transformation with zero translation.
Let $\Delta_{ij,v}^k$ denote the relative pose between views $I_{i,v}$ and $I_{j,v}$ predicted by the geometry transformer, with its translation rescaled to the common scale (Sec.~\ref{sec:scale}).
We measure the discrepancy between the predicted and graph relative poses using the local residual:

\begin{equation}
    r_{ij,v}^k =
    \operatorname{Log}\left(
        (\Delta_{ij,v}^k)^{-1}
        X_{i,v}^{-1}X_{j,v}
    \right),
    \label{eq:view_factor}
\end{equation}
where $\operatorname{Log}$ maps the transformation error to a six-dimensional residual vector.
Details are provided in the supplementary material.

\subsection{Panoramic loop closure}
\label{sec:loop}
In a long sequence, the camera may revisit previously observed locations, resulting in temporally distant images that capture overlapping scene regions.
These revisits provide additional constraints on the camera trajectory, which can be used to reduce the drift accumulated along the sequence.

\paragrapht{Loop detection.}
Following VGGT-Long~\citep{deng2026vggt}, we detect loops by comparing perspective views with the cosine similarity of their SALAD descriptors~\citep{izquierdo2024optimal}.
Existing methods either require a single view pair to be highly similar~\citep{deng2026vggt} or require all views of two panoramas to be similar~\citep{huang2026rigor}.
For panoramic inputs, however, two panoramas captured at nearby positions upon a revisit do not necessarily have all of their perspective views similar, as some parts of the scene may be occluded or appear different due to the offset between the cameras. 
We therefore adaptively adjust the similarity threshold to the number of similar views: we detect a loop between two temporally distant panoramas if at least $n$ of their view pairs have a similarity exceeding $\tau_n$ that increases as $n$ decreases. We collect all detected loops into a set $\mathcal{L}$, where each loop is used to construct the loop closure constraints in the pose graph.

\paragrapht{Loop chunk construction.}
For each detected loop connecting panoramas of different chunks, we take a few panoramas around each of them with a constant temporal stride.
We then combine them into a loop chunk and reconstruct it with a single inference of the geometry transformer.
To distinguish loop chunks from the chunks constructed in Sec.~\ref{sec:local_recon}, we refer to the latter as \textit{local chunks}.

\paragrapht{Pose graph integration.}
We incorporate the reconstructed loop chunks into the panoramic pose graph, whose nodes are already constructed from the local chunks.
For each panorama in a loop chunk, we first compute its common panoramic pose as in Sec.~\ref{sec:local_recon}.
We then add an edge between every pair of panoramas from the two sides of the loop.
Let $\Delta_{ij}^L$ denote the relative pose between the common panoramic poses of nodes $i$ and $j$ in loop chunk $L$, with its translation rescaled to the common scale (Sec.~\ref{sec:scale}).
The corresponding loop residual is:
\begin{equation}
    r_{ij}^L =
    \operatorname{Log}\left(
    (\Delta_{ij}^L)^{-1}X_i^{-1}X_j
    \right).
    \label{eq:loop_factor}
\end{equation}
These loop edges connect temporally distant nodes, allowing the optimization to reduce the drift accumulated along the sequence.

\begin{figure*}[t]
    \centering
    \includegraphics[width=\linewidth]{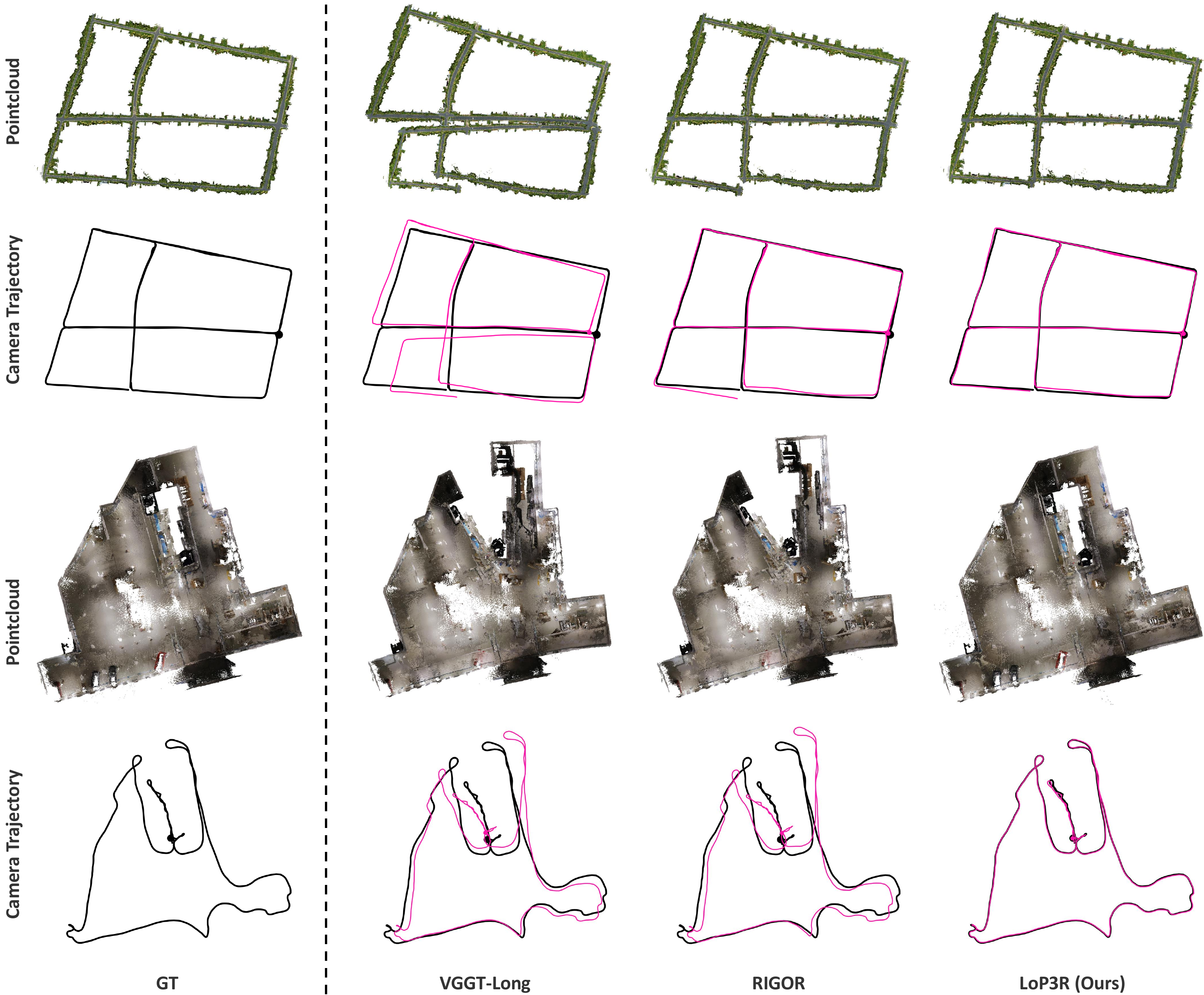}
    \vspace{-10pt}
    \caption{
        \textbf{Qualitative comparisons} of \method and baselines against the ground truth. We visualize point clouds and camera trajectories.
    }
    \label{fig:main_qual}
    \vspace{-10pt}
\end{figure*}

\subsection{Optimization}
\label{sec}
We jointly optimize the nodes using the relative pose residuals:
\begin{equation}
  \begin{aligned}
    \{X_i^*\} = 
    & \arg\min_{\{X_i\}} \;  \sum_{k,v,i,j} w_{ij}\, \rho\big(\|r_{ij,v}^k\|\big)  \\ &+ \sum_{L,i,j} w_L\, \rho\big(\|r_{ij}^L\|\big),
  \end{aligned}
  \label{eq:objective}
\end{equation}
where $\rho$ denotes the Huber loss~\citep{huber1992robust}, and $w_{ij}$ and $w_L$ are the weights of the local and loop residuals.
The weights are defined as:
\begin{equation}
  w_{ij} = \frac{\kappa}{V} \exp\!\left(-\frac{j-i}{\ell}\right), \quad
  w_L = \frac{\kappa_L}{|A||B|},
  \label{eq:weights}
\end{equation}
where $A$ and $B$ denote the two windows of loop chunk $L$.
The local weight down-weights temporally distant node pairs and keeps the total weight of each node pair independent of $V$, while the loop weight ensures that each loop contributes the same total weight regardless of the window size.

We minimize Eq.~\eqref{eq:objective} using Levenberg-Marquardt~\citep{levenberg1944method} on $\mathrm{SE}(3)$.
Details of the relative pose normalization, factor weights, and initialization are provided in the supplementary material.

\begin{table*}[t]
  \begin{minipage}[t]{\textwidth}
  \vspace{20pt}
  \centering
  \caption{\textbf{Ablation on panoramic pose graph design.} We compare different choices of nodes and edges. \textit{Chunk} denotes chunk-level transformations, \textit{View} denotes perspective view poses, and \textit{Pano.} denotes common panoramic poses. Our design (highlighted) uses panoramic nodes with view-wise edges.}
  \label{tab:graph}
  \small
  \begin{tabular}{cc|ccc|ccc|ccc}
    \toprule
    \multirow{2}{*}{Node} & \multirow{2}{*}{Edge}
      & \multicolumn{3}{c|}{Hilti~\citep{centanni2026hilti}}
      & \multicolumn{3}{c|}{PanoCity~\citep{guo2026panovggt}}
      & \multicolumn{3}{c}{360Loc~\citep{huang2024360loc}} \\
    \cmidrule(lr){3-5} \cmidrule(lr){6-8} \cmidrule(lr){9-11}
    & & ATE (m) & RPE$_r$ ($^\circ$)  & RPE$_t$ (m)
      & ATE (m) & RPE$_r$ ($^\circ$) & RPE$_t$ (m)
      & ATE (m) & RPE$_r$ ($^\circ$) & RPE$_t$ (m) \\
    \midrule
    Chunk & Chunk & 0.201 & 1.328 & 0.191 & 7.111 & 1.130 & 1.404 & 0.733 & 0.745 & 0.159 \\
    View & View  & \underline{0.159} & \underline{1.046} & \underline{0.159} & \underline{6.506} & \underline{0.779} & \underline{1.399} & 0.622 & \underline{0.507} & 0.144 \\
    Pano. & Pano.   & 0.184 & 1.220 & 0.178 & 7.498 & 0.997 & 1.446 & \underline{0.609} & 0.609 & \underline{0.139} \\
    \rowcolor{orange!20} Pano. & View & \textbf{0.146} & \textbf{0.957} & \textbf{0.145} & \textbf{5.460} & \textbf{0.341} & \textbf{1.219} & \textbf{0.574} & \textbf{0.295} & \textbf{0.133} \\
    \bottomrule
  \end{tabular}
  \end{minipage}

    \begin{minipage}[t]{\textwidth}
    \vspace{10pt}
      \centering
      \caption{\textbf{Robustness to outliers.} We inject synthetic outliers into $10\%$ of the perspective views (view outliers) of the ground-truth chunk poses, and compare different pose graph designs.}
      \label{tab:noise_view}
      \small
      \begin{tabular}{ll|ccc|ccc|ccc}
          \toprule
          \multirow{2}{*}{Node} & \multirow{2}{*}{Edge}
            & \multicolumn{3}{c|}{Hilti~\citep{centanni2026hilti}}
            & \multicolumn{3}{c|}{PanoCity~\citep{guo2026panovggt}}
            & \multicolumn{3}{c}{360Loc~\citep{huang2024360loc}} \\
          \cmidrule(lr){3-5} \cmidrule(lr){6-8} \cmidrule(lr){9-11}
          & & ATE (m) & RPE$_r$ ($^\circ$) & RPE$_t$ (m) & ATE (m) & RPE$_r$ ($^\circ$) & RPE$_t$ (m) & ATE (m) & RPE$_r$ ($^\circ$) & RPE$_t$ (m) \\
          \midrule
          Chunk & Chunk & \underline{0.099} & 1.811 & \underline{0.078} & 1.293 & 1.803 & \underline{0.970} & 0.156 & 1.831 & \underline{0.098} \\
          View & View & 0.116 & \underline{1.238} & 0.113 & \underline{1.245} & \underline{1.357} & 1.416 & \underline{0.126} & \underline{1.335} & 0.138 \\
          Pano. & Pano. & 0.132 & 1.420 & 0.134 & 1.699 & 1.478 & 1.603 & 0.174 & 1.494 & 0.160 \\
          \rowcolor{orange!20} Pano. & View & \textbf{0.090} & \textbf{0.582} & \textbf{0.055} & \textbf{0.697} & \textbf{0.613} & \textbf{0.604} & \textbf{0.071} & \textbf{0.626} & \textbf{0.061} \\
          \bottomrule
    \end{tabular}
  \end{minipage}
    \begin{minipage}[t]{\columnwidth}
        \vspace{5pt}
            \begin{minipage}[t]{\columnwidth}
            \centering
            \caption{\textbf{Ablation on loop design.} We compare our \textit{panoramic loop} (Panoramic) against the \textit{generic loop} (Generic) of VGGT-Long~\citep{deng2026vggt} and the \textit{cyclic loop} (Cyclic) of RIGOR~\citep{huang2026rigor}.}
            \label{tab:loop}
            \small
            \begin{tabular}{l|ccc}
            \toprule
            \multirow{2}{*}{Loop type} & \multicolumn{3}{c}{PanoCity~\citep{guo2026panovggt}}\\
            \cmidrule(lr){2-4}
            & ATE (m) & RPE$_r$ ($^\circ$) & RPE$_t$ (m) \\
            \midrule
            None & 20.284 & 0.349 & 2.099 \\
            Generic & 9.326 & \underline{0.345} & 1.533 \\
            Cyclic & \underline{7.685} & 0.346 & \underline{1.377} \\
            \rowcolor{orange!20} Panoramic & \textbf{5.460} & \textbf{0.341} & \textbf{1.219} \\
            \bottomrule
            \end{tabular}
            \end{minipage}
            \begin{minipage}[t]{\columnwidth}
            \vspace{20pt}
            \centering
            \caption{\textbf{Comparison on number of perspective views.}}
            \label{tab:num_view}
            \small
            \begin{tabular}{c|cccc}
            \toprule
            \multirow{2}{*}{View} & \multicolumn{4}{c}{PanoCity~\citep{guo2026panovggt}}\\
            \cmidrule(lr){2-5}
            & ATE (m) & RPE$_r$ ($^\circ$) & RPE$_t$ (m) & Latency (s) \\
            \midrule
            4 & 12.396 & 0.563 & 2.322 & \textbf{142}\\
            \rowcolor{orange!20} 6 & \underline{5.460} & \underline{0.341} & \underline{1.219} & \underline{204}\\
            8 & \textbf{5.032} & \textbf{0.311} & \textbf{1.179}& 280\\
            \bottomrule
            \end{tabular}
            \end{minipage}
    \end{minipage}
    \hfill
    \begin{minipage}[t]{\columnwidth}
        \vspace{5pt}
        \begin{minipage}[t]{\columnwidth}
        \centering
        \caption{\textbf{Analysis of detected loops.} 
        For each loop detection method, we evaluate the camera accuracy on the timesteps that constitute its loop chunks. We compare the general loop detection of VGGT-Long~\citep{deng2026vggt} and our panoramic loop detection on PanoCity.}
        \label{tab:loop_contrib}
        \small
        \begin{tabular}{c|ccc}
            \toprule
            \multirow{2}{*}{w/ loop} & \multicolumn{3}{c}{PanoCity~\citep{guo2026panovggt}} \\
            & ATE (m) & RPE$_r$ ($^\circ$) & RPE$_t$ (m)\\
            \midrule
            \rowcolor{orange!20} \multicolumn{4}{c}{\textbf{Generic Loop}} \\
            \midrule
            \xmark & 7.68 & \textbf{0.294} & 1.085 \\
            \cmark & \textbf{6.30} & 0.300 & \textbf{0.948} \\
            \midrule
            \rowcolor{orange!20} \multicolumn{4}{c}{\textbf{Panoramic Loop}} \\
            \midrule
            \xmark & 7.54 & 0.279 & 0.919 \\
            \cmark & \textbf{3.86} & \textbf{0.267} & \textbf{0.648} \\
            \bottomrule
        \end{tabular}
        \end{minipage}
        \begin{minipage}[t]{\columnwidth}
            \vspace{5pt}
            \centering
            \caption{\textbf{Ablation on scale alignment.}}
            \label{tab:scale_abl}
            \resizebox{0.9\linewidth}{!}{
            \begin{tabular}{l|ccc}
            \toprule
            \multirow{2}{*}{Method} & \multicolumn{3}{c}{PanoCity~\citep{guo2026panovggt}} \\
            & ATE (m) & RPE$_r$ ($^\circ$) & RPE$_t$ (m)\\
            \midrule
            3D Point & 9.169 & 0.365 & 2.081\\
            \rowcolor{orange!20} Depth only (Ours) & \textbf{5.460} & \textbf{0.341} & \textbf{1.219} \\
            \bottomrule
            \end{tabular}
            }
            \end{minipage}

    \end{minipage}
\end{table*}
\section{Experiments}
\label{sec:exp}
\subsection{Experimental setup}
\label{sec:exp:setup}
\paragrapht{Implementation details.}
We use three geometry transformers as backbones: VGGT-$\Omega$~\citep{wang2026vggtomega}, Depth Anything 3 (DA3)~\citep{lin2025depth}, and $\pi^3$~\citep{wang2026pi}.
For each model, we resize the perspective images to the resolution used for its training, \ie, $688 \times 384$ for VGGT-$\Omega$, $504 \times 280$ for DA3, and $518 \times 294$ for $\pi^3$.
Unless otherwise specified, we extract $V{=}6$ perspective views from each panorama at yaw angles $0^\circ, 60^\circ, \dots, 300^\circ$ with a $90^\circ$ horizontal field of view, yielding a $30^\circ$ overlap between adjacent views.
We set the chunk size to $M{=}10$ timesteps, resulting in $MV=60$ images, with $5$ overlapping timesteps ($30$ images) between adjacent chunks.
For loop detection, we decrease $\tau_n$ linearly from $\tau_1{=}0.75$ to $\tau_V{=}0.45$.
For each loop chunk, we sample $5$ panoramas around each side of the loop with a stride of $4$ timesteps.
This yields $10$ panoramas ($60$ perspective images) per loop chunk, the same number of images as a local chunk.
For scale alignment, we set $\gamma{=}0.1$ in Eq.~\eqref{eq:scale_eq} and discard images with fewer than $30$ pixels in $\Omega_{i,v}$.

\paragrapht{Evaluation protocol.}
We evaluate \method against baselines on three long panoramic sequence benchmarks: Hilti-Trimble-Oxford Dataset (Hilti)~\citep{centanni2026hilti}, PanoCity~\citep{guo2026panovggt}, and 360Loc~\citep{huang2024360loc}, which provide ground-truth camera trajectory annotations.
In addition, we mask dynamic humans with Grounded-SAM2~\citep{ren2024grounded} and set the confidence of their pixels to zero.

We compare \method against learning-based methods (Lingbot-MAP~\citep{chen2026geometric} and Scal3R~\citep{lin2026scal3r}) and training-free methods (MASt3R-SLAM~\citep{murai2025mast3r}, VGGT-SLAM 2.0~\citep{maggio2026vggt}, VGGT-Long~\citep{deng2026vggt}, and RIGOR~\citep{huang2026rigor}).
Since VGGT-SLAM 2.0, VGGT-Long, and RIGOR are also built on feed-forward geometry transformers, we replace their backbone with each of the three models for a fair comparison and evaluate them alongside \method under the same backbone.
Since all methods recover trajectories only up to a similarity transformation, we align each estimated trajectory to the ground truth with $\mathrm{Sim}(3)$ before evaluation.

We evaluate the estimated panoramic camera trajectory using the absolute trajectory error (ATE) and the relative pose error in translation (RPE$_t$) and rotation (RPE$_r$), where RPE is computed between timesteps that are $10$ frames apart.
All metrics are averaged over the sequences of each dataset.

\subsection{Main results}
\paragrapht{Quantitative comparison.}
\label{sec:exp:main}
Table~\ref{tab:main} reports the camera trajectory accuracy on the three benchmarks.
For every backbone, \method outperforms all baselines across all datasets and metrics, including Lingbot-MAP, Scal3R, and MASt3R-SLAM evaluated with their original models, and VGGT-SLAM 2.0, VGGT-Long, and RIGOR built on the same backbone.
These results demonstrate the effectiveness and generalizability of our panorama-aware pipeline.

\begin{figure*}[t]
    \centering
    \includegraphics[width=\linewidth]{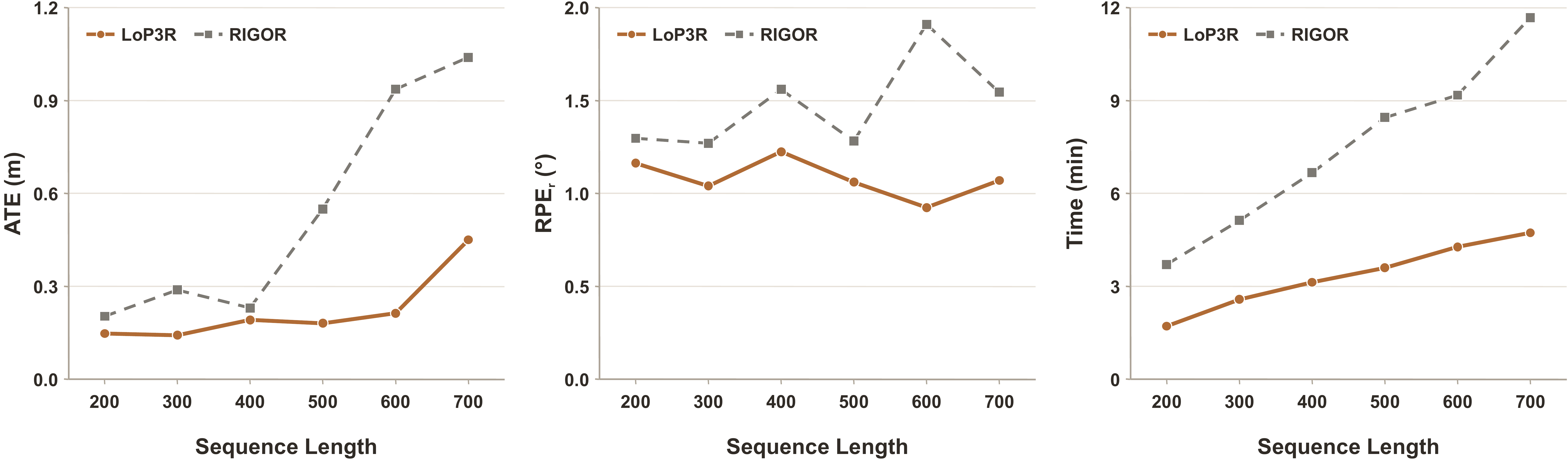}
    \vspace{-10pt}
    \caption{
        \textbf{Scalability to sequence length.} 
        We compare \method with RIGOR on PanoCity with sequence lengths from $200$ to $700$ frames, reporting ATE, RPE$_r$, and inference time.
    }
    \label{fig:cost graph}
    \vspace{-10pt}
\end{figure*}

\paragrapht{Qualitative comparison.}
Fig.~\ref{fig:main_qual} visualizes the reconstructed point clouds and estimated camera trajectories of VGGT-Long~\citep{deng2026vggt}, RIGOR~\citep{huang2026rigor}, and \method. 
\method produces trajectories and point clouds that closely match the ground truth, successfully closing loops when the camera revisits previously observed locations.
In contrast, RIGOR and VGGT-Long fail to close these loops and suffer from error drift accumulated along the sequence, resulting in misaligned and duplicated structures.
These results demonstrate the effectiveness of our panorama-aware pipeline in maintaining global consistency over long panoramic sequences.

\subsection{Ablation and analysis}
\label{sec:exp:ablation}
We use DA3~\citep{lin2025depth} as the geometry transformer for all ablation studies and analyses.

\paragrapht{Ablation on panoramic pose graph.}
In Sec.~\ref{sec:pose_graph}, we propose the panoramic pose graph, which uses common panoramic poses as nodes and relative poses between perspective views facing the same direction as edges.
Alternatively, the graph can be constructed with
(i) chunk-level nodes connected by relative transformations between chunks, as in VGGT-Long~\citep{deng2026vggt} and RIGOR~\citep{huang2026rigor},
(ii) perspective view poses as nodes with their relative poses as edges, or
(iii) common panoramic poses as nodes with a single panoramic relative pose per node pair as edges.
We compare our design against these alternatives on Hilti, PanoCity, and 360Loc.
As shown in Table~\ref{tab:graph}, our design outperforms all alternatives on all metrics across all benchmarks.

\paragrapht{Robustness to view outliers.}
To evaluate the robustness of each pose graph design against erroneous predictions, we conduct controlled experiments with synthetic outliers.
We replace the predicted poses of each chunk with the ground-truth poses and individually perturb the rotations and camera centers of a randomly selected $10\%$ of the perspective views.
Table~\ref{tab:noise_view} shows that our design achieves the lowest errors on all metrics across all benchmarks.
Notably, it reduces RPE$_r$ by more than half compared to any other design, demonstrating its robustness to erroneous view predictions.

\paragrapht{Ablation on loop design.}
We compare our panoramic loop detection with two alternatives: the general loop detection of VGGT-Long~\citep{deng2026vggt}, which detects a loop from the similarity of a single view pair, and the cyclic loop detection of RIGOR~\citep{huang2026rigor}, which compares each view with all views of the other panorama.
Table~\ref{tab:loop} shows that our panoramic loop detection achieves the lowest errors on all metrics, substantially reducing ATE compared to the other strategies.

\paragrapht{Number of perspective views.}
We analyze the effect of the number of perspective views $V$ extracted from each panorama.
Table~\ref{tab:num_view} shows that $V{=}4$ achieves the shortest latency but significantly degrades accuracy.
Increasing to $V{=}8$ yields the lowest errors at the cost of the longest latency.
$V{=}6$ achieves accuracy comparable to $V{=}8$ while being much faster, so we adopt it as our default setting.

\paragrapht{Loop analysis.}
To analyze the quality of the loops found by each loop detection method, we evaluate the camera accuracy on the timesteps that constitute the detected loop chunks, with and without loop closure.
We compare our panoramic loop detection with the generic loop detection of VGGT-Long~\citep{deng2026vggt} on PanoCity.
Table~\ref{tab:loop_contrib} shows that the loops detected by both methods reduce ATE and RPE$_t$, while RPE$_r$ remains nearly unchanged.
The gain is considerably larger for the loops detected by our panoramic loop detection, which reduce ATE by nearly half, whereas those detected by the generic loop detection yield a much smaller reduction.
This suggests that our panoramic loop detection finds more informative loops.

\paragrapht{Ablation on scale alignment.}
We compare our scale alignment with that of prior chunk-based methods~\citep{deng2026vggt, huang2026rigor} on PanoCity.
While these methods estimate the relative scale between chunks from 3D points, ours relies only on the predicted depths of the shared images.
As shown in Table~\ref{tab:scale_abl}, our depth-based scale alignment achieves lower errors than the point-based alternative on all metrics.
This is likely because point-based alignment is affected by errors in both pose and depth predictions, whereas ours is affected only by depth errors.

\paragrapht{Scalability to sequence length.}
We further compare \method with RIGOR on PanoCity while varying the sequence length from $200$ to $700$ frames.
As shown in Fig.~\ref{fig:cost graph}, \method achieves lower ATE and RPE$_r$ than RIGOR at all sequence lengths.
In particular, the ATE of RIGOR increases rapidly as the sequence grows, whereas \method maintains a low error over most lengths.
\method is also substantially more efficient, requiring less inference time at every length, with the difference growing for longer sequences.
This highlights the suitability of \method for reconstructing large environments from long panoramic sequences, offering both higher accuracy and greater efficiency.

\section{Conclusion}
\label{sec:conclusion}

We presented \method, a chunk-based pipeline for reconstructing large environments from long panoramic sequences with pretrained feed-forward geometry transformers. Unlike existing chunk-based pipelines, which ignore or only partially exploit the panoramic structure shared by perspective views projected from the same panorama, \method incorporates this structure into global optimization through a panoramic pose graph with one node per panorama, which preserves this structure by construction.
This enables \method to refine camera poses jointly within and across chunks, while panoramic loop closure further reduces long-range drift.
Experiments on multiple benchmarks show that \method achieves state-of-the-art reconstruction accuracy with high computational efficiency and consistent gains across different reconstruction backbones.


{
    \small
    \bibliographystyle{ieeenat_fullname}
    \bibliography{main}
}

\clearpage
\setcounter{page}{1}
\maketitlesupplementary

\appendix
\renewcommand{\theHsection}{supp.\Alph{section}}
\crefname{appendix}{Sec.}{Secs.}\Crefname{appendix}{Section}{Sections}
\crefname{subappendix}{Sec.}{Secs.}\Crefname{subappendix}{Section}{Sections}

\makeatletter
\let\suppl@origsection\section
\let\suppl@origsubsection\subsection
\renewcommand{\section}{\@ifstar{\suppl@origsection*}{\suppl@section}}
\newcommand{\suppl@section}[1]{%
  \suppl@origsection{#1}%
  \addcontentsline{stoc}{section}{\protect\numberline{\thesection.}#1}}
\renewcommand{\subsection}{\@ifstar{\suppl@origsubsection*}{\suppl@subsection}}
\newcommand{\suppl@subsection}[1]{%
  \suppl@origsubsection{#1}%
  \addcontentsline{stoc}{subsection}{\protect\numberline{\thesubsection.}#1}}

\newcommand{\supplcontents}{%
  \begingroup
  \small
  \setlength{\parskip}{0pt}%
  \c@tocdepth=2
  \renewcommand{\@pnumwidth}{1.2em}%
  \renewcommand{\@tocrmarg}{2em}%
  \renewcommand{\l@section}[2]{%
    \addvspace{0.45em}%
    \@dottedtocline{1}{0em}{1.6em}{\bfseries ##1}{\bfseries ##2}}%
  \renewcommand{\l@subsection}{\@dottedtocline{2}{1.6em}{2.5em}}%
  \noindent\rule{\linewidth}{0.6pt}\par\nobreak\vspace{-0.2em}%
  \@starttoc{stoc}%
  \vspace{0.2em}\noindent\rule{\linewidth}{0.6pt}\par
  \endgroup
  \vspace{0.8em}}
\makeatother

\section*{Overview}
This supplementary material provides additional details and experiments for \method.
\cref{supp:method_detail} describes our method in more detail, including how the perspective poses are merged into panoramic poses (\cref{supp:merge}), how the chunk scales are jointly estimated (\cref{supp:scale}), and how the panoramic pose graph is constructed (\cref{supp:pose_graph}).
\cref{supp:impl_Detail} provides the remaining implementation details, including the datasets, the hyperparameters, and the baseline settings.
Finally, \cref{supp:abl} presents further ablation studies and analysis, along with additional qualitative results.

\supplcontents

\section{Additional method details}
\label{supp:method_detail}
In this section, we provide further details of our methodology.
We first describe how the predicted perspective cameras are merged into a panoramic camera (Sec.~\ref{supp:merge}), and then provide the details of the chunk scale estimation (Sec.~\ref{supp:scale}).
Finally, we provide the full formulation of panoramic pose graph (Sec.~\ref{supp:pose_graph}).

\subsection{Panoramic camera composition}
\label{supp:merge}
We provide the detailed formulation of panoramic pose composition described in Sec.~\textcolor{cvprblue}{3.1}.
Let $R_{i,v}^k$ and $t_{i,v}^k$ denote the rotation and translation of perspective view $v$ at timestep $i$ predicted in chunk $k$.
Since the $V$ views are derived from the same panorama, we merge their poses into a single panoramic pose:
\begin{equation}
    \{(R_{i,v}^k, t_{i,v}^k)\}_{v=0}^{V-1}
    \;\mapsto\; (\hat R_i^k, \hat t_i^k).
\end{equation}

\paragrapht{Panoramic rotation.}
Given the shared panoramic camera, mapping each predicted rotation to the panoramic camera frame should yield an identical rotation $Q_v^\top R_{i,v}^k$ for all $V$ views.
In practice, these rotations differ because the geometry transformer predicts each view independently, thus we enforce the predicted rotations to satisfy the constraint.
However, the columns of the arithmetic mean of rotation matrices are generally no longer orthonormal, making it not a valid rotation matrix.
We therefore compute the panoramic rotation closest to their sum in the Frobenius norm:
\begin{equation}
  \hat R_i^k = \operatorname*{arg\,min}_{R \in \mathrm{SO}(3)} \Big\| R - \sum_{v=0}^{V-1} Q_v^\top R_{i,v}^k \Big\|_F,
\end{equation}
which is solved in closed form via SVD.
This is equivalent to the chordal $L_2$ mean of the $V$ rotations.

\paragrapht{Panoramic translation.}
Derived from the same panorama, all $V$ perspective views at a timestep should share a single camera center.
Similar to the rotations, the predicted camera centers $\mathbf c_{i,v}^k = -(R_{i,v}^k)^\top t_{i,v}^k$ differ across views.
We therefore take their per-coordinate median as the panoramic camera center $\hat{\mathbf c}_i^k$.
The panoramic translation $\hat t_i^k$ is then recovered from $\hat{\mathbf c}_i^k$ using the panoramic rotation $\hat R_i^k$.

\subsection{Scale alignment}
\label{supp:scale}
We provide the detailed formulation of the chunk scale estimation described in Sec.~\textcolor{cvprblue}{3.2}.
Adjacent chunks share multiple images, and Eq.~(\textcolor{cvprblue}{2}) gives a separate estimate of the same ratio $s_a/s_b$ from each of them.
These estimates generally disagree because the depth errors of the two chunks vary across images.

To resolve these inconsistent constraints, we estimate all chunk scales jointly in the log domain.
For each image $I_{i,v}$ shared by chunks $a$ and $b$, let $r_{ab}^{i,v}$ denote the right-hand side of Eq.~(\textcolor{cvprblue}{2}).
We define the log-scale $z_a = \log s_a$, and convert each ratio into a linear constraint $z_a - z_b = \log r_{ab}^{i,v}$ and solve for all chunk scales jointly as:
\begin{equation}
  \{z_a^*\} = \operatorname*{arg\,min}_{\{z_a\},\, z_1 = 0}
  \sum_{(a,b,i,v) \in \mathcal O} \rho_\delta \big( z_a - z_b - \log r_{ab}^{i,v} \big),
\end{equation}
where $\mathcal O$ is the set of shared-image observations and $\rho_\delta$ is the Huber loss with threshold $\delta$.
The constraint $z_1 = 0$ corresponds to fixing $s_1 = 1$.
We minimize this objective with IRLS, which solves a weighted linear least-squares problem at each iteration, and recover the chunk scales as $s_a = \exp(z_a^*)$.

\subsection{Pose graph}
\label{supp:pose_graph}

\paragrapht{Translation normalization.}
Each chunk predicts translations in its own unit, and the magnitude of the translations also depends on the scene depth.
Without accounting for this, the same pose error yields larger translation residuals in open areas than in narrow ones, making a single Huber threshold and weighting unsuitable across scenes.
We therefore convert all translations into the common unit using the chunk scales (Sec.~\ref{supp:scale}) and measure them relative to the scene depth at each timestep.
For timestep $i$, we define the reference depth $d_i$ as the median predicted depth converted into the common unit,
\begin{equation}
  d_i = \frac{1}{s_{k_i}} \operatorname*{median}_{v} \Big( \operatorname*{median}_{p} D_{i,v}^{k_i}(p) \Big),
  \label{eq:ref_depth}
\end{equation}
where $k_i$ is the earlier of the local chunks that contain timestep $i$.
Since $d_i$ is defined once per timestep, all chunks containing timestep $i$ share the same reference depth.

\paragrapht{Local residual.}
We provide the detailed formulation of the local residual in Eq.~(\textcolor{cvprblue}{3}).
For every pair of timesteps $i<j$ in chunk $k$, the predicted relative pose of view $v$ is
\begin{equation}
  \Delta_{ij,v}^k = \Big( R_{i,v}^k (R_{j,v}^k)^\top,\; \frac{R_{i,v}^k (\mathbf c_{j,v}^k - \mathbf c_{i,v}^k)}{s_k\, d_j} \Big),
  \label{eq:rel_motion}
\end{equation}
where $\mathbf c_{i,v}^k$ is the camera center in Sec.~\ref{supp:merge}.
The division by $s_k$ converts the translation into the common unit, and the division by $d_j$ expresses the position of camera $j$ relative to the scene depth observed at $j$.
The graph relative pose $X_{i,v}^{-1}X_{j,v}$ is already in the common unit, since the nodes are initialized from the poses aligned to the common scale (Sec.~\textcolor{cvprblue}{3.2}) and optimized on $\mathrm{SE}(3)$, and we divide its translation by $d_j$ in the same way.
With both relative poses normalized identically, the residual $r_{ij,v}^k$ follows Eq.~(\textcolor{cvprblue}{3}), and its translational components are measured relative to the scene depth regardless of the chunk and the scene.

\paragrapht{Loop residual.}
The loop residual in Eq.~(\textcolor{cvprblue}{4}) is normalized in the same way: the translation of $\Delta_{ij}^L$ is divided by $s_L\, d_j$, where $s_L$ is the scale of the loop chunk estimated as in Sec.~\ref{supp:scale} from the images it shares with the local chunks, and the translation of $X_i^{-1}X_j$ is divided by $d_j$.

\section{Additional implementation details}
\label{supp:impl_Detail}
\subsection{Dataset details}
\paragrapht{Hilti-Trimble-Oxford (Hilti).}
Hilti~\citep{centanni2026hilti} is a construction-site dataset captured with a handheld 360$^\circ$ camera across ten floors of a building under construction, recorded over eight months.
We use 29 of the 30 sequences with LiDAR point clouds released by RIGOR~\citep{huang2026rigor}, following their setup.
Frames are sampled at $3$\,Hz.
Sequences range from $221$ to $833$ frames (median $459$), with trajectory lengths between $72$ and $350$\,m.

\paragrapht{PanoCity.}
PanoCity~\citep{guo2026panovggt} is a synthetic outdoor dataset rendered in Unreal Engine~5 with AirSim, covering three virtual cities.
From each city, we select five sequences: the shortest, the median, the longest, and two random ones, yielding $15$ sequences in total.
Sequences range from $73$ to $3{,}203$ frames (median 729), with consecutive frames about $5$\,m apart and trajectory lengths between $0.75$ and $16.0$\,km ($68.9$\,km in total).

\paragrapht{360Loc.}
360Loc~\citep{huang2024360loc} consists of four indoor and outdoor scenes on a university campus (Atrium, Concourse, Hall, and Piatrium), with metric 6-DoF ground-truth poses obtained by combining $360^\circ$ images with LiDAR.
We use all $18$ sequences across the four scenes, $12$ captured in daytime and $6$ at night, and keep every frame that has a ground-truth pose.
Sequences range from $189$ to $697$ frames (median 533), with consecutive frames about $0.5$\,m apart and trajectory lengths between 91 and 323\,m.

\paragrapht{Evaluation metrics.}
We evaluate the estimated camera trajectories with the absolute trajectory error (ATE) and the relative pose error (RPE) on all benchmarks.
ATE is the RMSE of the panoramic camera centers after $\mathrm{Sim}(3)$ alignment to the ground truth.
RPE$_r$ and RPE$_t$ are the rotation and translation errors of the relative motion between timesteps $10$ apart, averaged over all such pairs in a sequence.

\subsection{Hyperparameters}
\label{sec:suppl:impl}
\paragrapht{Scale estimation.}
We solve for the scales with at most $15$ IRLS iterations, setting the Huber threshold at each iteration to $1.345\,\hat\sigma$, where $\hat\sigma = 1.4826 \cdot \operatorname{median}|r|$ is the robust standard deviation of the current residuals $r$, with a lower bound of $0.005$.

\paragrapht{Pose graph optimization.}
In Eq.~(\textcolor{cvprblue}{6}) we set $\kappa{=}10$, $\ell{=}2$ timesteps, and $\kappa_L{=}10$.
The Huber threshold is fixed to twice the median norm of the residuals at the initialization, computed separately for the local and loop residuals.
We fix the first node and run Levenberg--Marquardt for at most $300$ iterations.

\begin{table*}
    \vspace{10pt}
      \centering
      \caption{\textbf{Robustness to view outliers at different outlier ratios.} We perturb $1\%$, $3\%$, $10\%$, and $20\%$ of the perspective views in the ground-truth chunk poses and compare different pose graph designs. The $10\%$ setting corresponds to Table~\textcolor{cvprblue}{3}.}
      \label{tab:supp_outlier}
      \small
      \begin{tabular}{ll|ccc|ccc|ccc}
          \toprule
          \multirow{2}{*}{Node} & \multirow{2}{*}{Edge}
            & \multicolumn{3}{c|}{Hilti~\citep{centanni2026hilti}}
            & \multicolumn{3}{c|}{PanoCity~\citep{guo2026panovggt}}
            & \multicolumn{3}{c}{360Loc~\citep{huang2024360loc}} \\
          \cmidrule(lr){3-5} \cmidrule(lr){6-8} \cmidrule(lr){9-11}
          & & ATE (m) & RPE$_r$ ($^\circ$) & RPE$_t$ (m) & ATE (m) & RPE$_r$ ($^\circ$) & RPE$_t$ (m) & ATE (m) & RPE$_r$ ($^\circ$) & RPE$_t$ (m) \\
          \midrule
          \rowcolor{gray!20} \multicolumn{11}{c}{\textbf{$\textbf{1\%}$ Outliers}} \\
          \midrule
          Chunk & Chunk & 0.074 & 0.556 & 0.042 & 0.502 & 0.518 & 0.416 & 0.060 & 0.600 & 0.045 \\
          View & View & \underline{0.058} & \underline{0.356} & \underline{0.036} & \underline{0.452} & \underline{0.366} & \underline{0.387} & \underline{0.046} & \underline{0.390} & \underline{0.041} \\
          Pano. & Pano. & 0.079 & 0.450 & 0.047 & 0.554 & 0.440 & 0.484 & 0.060 & 0.484 & 0.051 \\
          Pano. & View & \textbf{0.049} & \textbf{0.244} & \textbf{0.026} & \textbf{0.296} & \textbf{0.256} & \textbf{0.260} & \textbf{0.030} & \textbf{0.255} & \textbf{0.027} \\
          \midrule
          \rowcolor{gray!20} \multicolumn{11}{c}{\textbf{$\textbf{3\%}$ Outliers}} \\
          \midrule
          Chunk & Chunk & 0.098 & 0.939 & \underline{0.052} & 0.793 & 0.949 & \underline{0.571} & 0.092 & 0.966 & \underline{0.060} \\
          View & View & \underline{0.076} & \underline{0.591} & 0.056 & \underline{0.704} & \underline{0.673} & 0.692 & \underline{0.070} & \underline{0.640} & 0.065 \\
          Pano. & Pano. & 0.106 & 0.755 & 0.074 & 0.967 & 0.803 & 0.843 & 0.096 & 0.808 & 0.084 \\
          Pano. & View & \textbf{0.055} & \textbf{0.288} & \textbf{0.029} & \textbf{0.357} & \textbf{0.305} & \textbf{0.299} & \textbf{0.038} & \textbf{0.305} & \textbf{0.031} \\
          \midrule
          \rowcolor{gray!20} \multicolumn{11}{c}{\textbf{$\textbf{10\%}$ Outliers}} \\
          \midrule
          Chunk & Chunk & \underline{0.099} & 1.811 & \underline{0.078} & 1.293 & 1.803 & \underline{0.970} & 0.156 & 1.831 & \underline{0.098} \\
          View & View & 0.116 & \underline{1.238} & 0.113 & \underline{1.245} & \underline{1.357} & 1.416 & \underline{0.126} & \underline{1.335} & 0.138 \\
          Pano. & Pano. & 0.132 & 1.420 & 0.134 & 1.699 & 1.478 & 1.603 & 0.174 & 1.494 & 0.160 \\
          Pano. & View & \textbf{0.090} & \textbf{0.582} & \textbf{0.055} & \textbf{0.697} & \textbf{0.613} & \textbf{0.604} & \textbf{0.071} & \textbf{0.626} & \textbf{0.061} \\
          \midrule
          \rowcolor{gray!20} \multicolumn{11}{c}{\textbf{$\textbf{20\%}$ Outliers}} \\
          \midrule
          Chunk & Chunk & \textbf{0.159} & 2.613 & \textbf{0.117} & \underline{1.836} & 2.625 & \underline{1.463} & \underline{0.193} & 2.565 & \underline{0.142} \\
          View & View & 0.206 & \underline{1.942} & 0.186 & 2.080 & \underline{2.104} & 2.128 & 0.197 & \underline{1.950} & 0.215 \\
          Pano. & Pano. & 0.217 & 2.022 & 0.195 & 2.405 & 2.137 & 2.225 & 0.232 & 2.047 & 0.228 \\
          Pano. & View & \underline{0.197} & \textbf{1.312} & \underline{0.128} & \textbf{1.551} & \textbf{1.390} & \textbf{1.329} & \textbf{0.142} & \textbf{1.299} & \textbf{0.134} \\
          \bottomrule
    \end{tabular}
\end{table*}
\subsection{Baseline details}
\label{supp:baselines}
\paragrapht{Baselines with replaced backbones.}
For VGGT-Long~\citep{deng2026vggt}, RIGOR~\citep{huang2026rigor}, and VGGT-SLAM 2.0~\citep{maggio2026vggt}, we replace the backbone with each geometry transformer and provide the same $V{=}6$ perspective views as for \method.
VGGT-Long and RIGOR use the same chunks, input resolution, reference image selection, and human masks as \method.
For VGGT-SLAM 2.0, we treat the perspective views of each timestep as a single stream, use every frame as a keyframe, and set the submap size to $60$ images.

\paragrapht{Monocular baselines.}
MASt3R-SLAM~\citep{murai2025mast3r}, Lingbot-MAP~\citep{chen2026geometric}, and Scal3R~\citep{lin2026scal3r} take a monocular stream, for which we use the front perspective view of each panorama as a single stream.
MASt3R-SLAM, run without camera calibration, estimates poses only at keyframes, with the poses in between linearly interpolated and the last pose held after tracking is lost.

\section{Additional ablation and analysis}
\label{supp:abl}
As in the main paper, we adopt DA3~\citep{lin2025depth} for the geometry transformer backbone.

\subsection{Robustness to view outliers}
To compare the pose graph designs under varying levels of prediction errors, we extend the outlier analysis in Table~\textcolor{cvprblue}{3} by varying the outlier ratio from $1\%$ to $20\%$.
Following the same protocol, we replace the predicted poses of each chunk with the ground-truth poses and perturb a randomly selected subset of the perspective views.
Each selected view is rotated by $5^\circ$ to $15^\circ$ about a random axis, and its camera center is shifted by $0.05$ to $0.3$ times the median scene depth.
As shown in Table~\ref{tab:supp_outlier}, our design achieves the lowest errors on all metrics across all benchmarks up to an outlier ratio of $10\%$.
At $20\%$, it still performs best on PanoCity and 360Loc, while the chunk-level graph attains lower ATE and RPE$_t$ on Hilti.
Nevertheless, our design remains comparable in these metrics and reduces RPE$_r$ by about half compared to the chunk-level graph.

\subsection{Ablation on edge design in the pose graph}
\begin{table*}[t]
  \begin{minipage}[t]{\textwidth}
  \vspace{20pt}
  \centering
  \caption{\textbf{Ablation on edge design.} In the panoramic pose graph, the panoramic pose nodes are connected by edges constructed from the local and loop chunks. We compare two edge designs for each type of chunk, where the edges are formed either per perspective view (\textit{View}) or between the merged panoramic poses (\textit{Pano.}). }
  
  \label{tab:supp_edge}
  \small
  \begin{tabular}{cc|ccc|ccc|ccc}
    \toprule
    \multirow{2}{*}{Local} & \multirow{2}{*}{Loop}
      & \multicolumn{3}{c|}{Hilti~\citep{centanni2026hilti}}
      & \multicolumn{3}{c|}{PanoCity~\citep{guo2026panovggt}}
      & \multicolumn{3}{c}{360Loc~\citep{huang2024360loc}} \\
    \cmidrule(lr){3-5} \cmidrule(lr){6-8} \cmidrule(lr){9-11}
    & & ATE (m) & RPE$_r$ ($^\circ$)  & RPE$_t$ (m)
      & ATE (m) & RPE$_r$ ($^\circ$) & RPE$_t$ (m)
      & ATE (m) & RPE$_r$ ($^\circ$) & RPE$_t$ (m) \\
    \midrule
    Pano. & Pano. & \underline{0.155} & 1.070 & 0.153 & 5.764 & 0.792 & 1.303 & \underline{0.610} & 0.510 & \underline{0.140}  \\
    Pano. & View  & 0.156 & 1.070 & 0.156 & 5.756 & 0.796 & 1.331 & 0.700 & 0.509 & 0.152\\
    View & View  & \textbf{0.146} & \textbf{0.954} & \underline{0.147} & \underline{5.492} & \underline{0.345} & \underline{1.241} & 0.634 & \textbf{0.291} & 0.144\\
    \rowcolor{orange!20} View & Pano. & \textbf{0.146} & \underline{0.957} & \textbf{0.145} & \textbf{5.460} & \textbf{0.341} & \textbf{1.219} & \textbf{0.574} & \underline{0.295} & \textbf{0.133}  \\
    \bottomrule
  \end{tabular}
  \end{minipage}
  \begin{minipage}[t]{\textwidth}
  \vspace{20pt}
  \centering
  \caption{\textbf{Point cloud reconstruction accuracy.} We report the Chamfer distance (CD), accuracy (Acc.), and completeness (Comp.) in meters, and the F-score (F@$\tau$) at a distance threshold of $\tau$ meters.}
  \label{tab:supp_pcd}
  \small
  \begin{tabular}{l|ccccc|ccccc}
    \toprule
\multirow{2}{*}{Method}
  & \multicolumn{5}{c|}{PanoCity~\citep{guo2026panovggt}}
  & \multicolumn{5}{c}{360Loc~\citep{huang2024360loc}} \\
    \cmidrule(lr){2-6} \cmidrule(lr){7-11}
    & CD $\downarrow$ & Acc. $\downarrow$ & Comp. $\downarrow$ & F@1.0 $\uparrow$ & F@5.0 $\uparrow$ 
    & CD $\downarrow$ & Acc. $\downarrow$ & Comp. $\downarrow$ & F@0.25 $\uparrow$ & F@1.0 $\uparrow$ \\
    \midrule
    VGGT-Long & 3.749 & 4.315 & 3.183 & 0.330 & 0.775 & 0.762 & 1.131 & 0.394 & 0.374 & 0.755 \\
    RIGOR  & 3.197 & 3.684 & 2.710 & 0.347 & 0.821 & 0.669 & 0.964 & 0.375 & 0.433 & 0.803 \\
    \rowcolor{orange!20} \method (Ours) & \textbf{1.780} & \textbf{2.039} & \textbf{1.521} & \textbf{0.554} & \textbf{0.936} & \textbf{0.517} & \textbf{0.772} & \textbf{0.262} & \textbf{0.535} & \textbf{0.872} \\
    \bottomrule
  \end{tabular}
  \end{minipage}  

  \begin{minipage}[t]{\textwidth}
  \vspace{20pt}
  \centering
      \caption{\textbf{Pose graph designs under different loop closure settings.} We compare the pose graph designs without loop closure (\textit{No Loop}), with the generic loop detection of VGGT-Long~\citep{deng2026vggt} (\textit{Generic Loop}), and with our panoramic loop detection (\textit{Panoramic Loop}).}
      \label{tab:supp_graph_loop}
      \small
      \begin{tabular}{ll|ccc|ccc|ccc}
          \toprule
          \multirow{2}{*}{Node} & \multirow{2}{*}{Edge}
            & \multicolumn{3}{c|}{Hilti~\citep{centanni2026hilti}}
            & \multicolumn{3}{c|}{PanoCity~\citep{guo2026panovggt}}
            & \multicolumn{3}{c}{360Loc~\citep{huang2024360loc}} \\
          \cmidrule(lr){3-5} \cmidrule(lr){6-8} \cmidrule(lr){9-11}
          & & ATE (m) & RPE$_r$ ($^\circ$) & RPE$_t$ (m) & ATE (m) & RPE$_r$ ($^\circ$) & RPE$_t$ (m) & ATE (m) & RPE$_r$ ($^\circ$) & RPE$_t$ (m) \\
          \midrule
          \rowcolor{gray!20} \multicolumn{11}{c}{\textbf{No Loop}} \\
          \midrule
          Chunk & Chunk & 0.766 & 1.604 & 0.487 & \underline{34.744} & 1.106 & \underline{2.283} & 1.823 & 0.714 & 0.242  \\
          View & View & \underline{0.757} & \underline{1.404} & \underline{0.479} & 63.793 & \underline{0.975} & 4.963 & \underline{1.784} & \underline{0.568} & 0.241 \\
          Pano. & Pano. & 0.768 & 1.589 & 0.489 & 35.274 & 1.036 & 2.412 & 1.809 & 0.661 & \underline{0.238}  \\
          Pano. & View & \textbf{0.698} & \textbf{1.327} & \textbf{0.454} & \textbf{20.284} & \textbf{0.349} & \textbf{2.099} & \textbf{1.571} & \textbf{0.304} & \textbf{0.230}  \\
          \midrule
          \rowcolor{gray!20} \multicolumn{11}{c}{\textbf{Generic Loop}} \\
          \midrule
          Chunk & Chunk & 0.657 & 1.671 & 0.527 & 13.600 & 1.117 & \underline{1.684} & 1.590 & 0.716 & 0.216  \\
          View & View & \textbf{0.484} & \underline{1.270} & \textbf{0.387} & \underline{11.084} & \underline{0.806} & 1.764 & \underline{1.562} & \underline{0.567} & 0.215 \\
          Pano. & Pano. & 0.676 & 1.657 & 0.545 & 13.677 & 1.011 & 1.787 & 1.575 & 0.662 & \underline{0.213}  \\
          Pano. & View & \underline{0.508} & \textbf{1.218} & \underline{0.410} & \textbf{9.326} & \textbf{0.345} & \textbf{1.533} & \textbf{1.355} & \textbf{0.307} & \textbf{0.206}  \\
          \midrule
          \rowcolor{gray!20} \multicolumn{11}{c}{\textbf{Panoramic Loop}} \\
          \midrule
          Chunk & Chunk & 0.201 & 1.328 & 0.191 & 7.111 & 1.130 & 1.404 & 0.733 & 0.745 & 0.159  \\
          View & View & \underline{0.159} & \underline{1.046} & \underline{0.159} & \underline{6.506} & \underline{0.779} & \underline{1.399} & 0.622 & \underline{0.507} & 0.144  \\
          Pano. & Pano. & 0.184 & 1.220 & 0.178 & 7.498 & 0.997 & 1.446 & \underline{0.609} & 0.609 & \underline{0.139}  \\
          Pano. & View & \textbf{0.146} & \textbf{0.957} & \textbf{0.145} & \textbf{5.460} & \textbf{0.341} & \textbf{1.219} & \textbf{0.574} & \textbf{0.295} & \textbf{0.133}  \\
          \bottomrule
    \end{tabular}
  \end{minipage}

\end{table*}
Table~\ref{tab:supp_edge} compares the edge designs of the local and loop chunks in the panoramic pose graph.
Our final design, which uses per-view edges for the local chunks and panoramic edges for the loop chunks, achieves the best results on most metrics.
On RPE$_r$ of Hilti and 360Loc, it achieves comparable results to using per-view edges for both chunk types.
These results demonstrate the effectiveness of combining per-view edges for local chunks with panoramic edges for loop chunks.

\begin{table*}[t]
  \begin{minipage}[t]{\textwidth}
  \vspace{20pt}
  \centering
  \caption{\textbf{Effect of the number of loops.} We report ATE (m) when each loop detection method uses at most the given number of loops per sequence, selected by their detection scores. `--' denotes that the result no longer changes because the method detects few or no additional loops.}
  \label{tab:supp_loop_budget}
  \small
  \begin{tabular}{l|ccc|ccc|ccc}
    \toprule
    \multirow{2}{*}{$\#$ Loop}
      & \multicolumn{3}{c|}{Hilti~\citep{centanni2026hilti}}
      & \multicolumn{3}{c|}{PanoCity~\citep{guo2026panovggt}}
      & \multicolumn{3}{c}{360Loc~\citep{huang2024360loc}} \\
    \cmidrule(lr){2-4} \cmidrule(lr){5-7} \cmidrule(lr){8-10}
      & Generic  & Cyclic  & Panoramic
      & Generic  & Cyclic  & Panoramic
      & Generic  & Cyclic  & Panoramic \\
    \midrule
    $\textbf{1}$ & 0.640 & 0.515 & 0.359 & 13.230 & 12.402 & 13.807 & \textbf{1.355} & 0.970 & 0.746 \\
    $\textbf{2}$ & 0.590 & 0.239 & 0.329 & 12.328 & 10.405 & 12.007 & 1.356 & 0.922 & 0.729 \\
    $\textbf{4}$ & 0.515 & 0.194 & 0.297 & 11.571 & 9.388 & 10.243 & \textbf{1.355} & 0.843 & 0.682 \\
    $\textbf{8}$ & \textbf{0.508} & \textbf{0.190} & 0.160 & 10.747 & 8.013 & 6.891 & -- & \textbf{0.841} & 0.575 \\
    $\textbf{16}$ & -- & -- & 0.153 & 10.346 & \textbf{7.688} & 5.914 & -- & -- & \textbf{0.563}\\
    $\textbf{32}$ & -- & -- & \textbf{0.146} & \textbf{9.442} & 7.756 & \textbf{5.872} & -- & -- & 0.571 \\
    \bottomrule
  \end{tabular}
  \end{minipage}

  \begin{minipage}[t]{\textwidth}
  \vspace{20pt}
  \centering
  \caption{\textbf{Cost decomposition.} Runtime in seconds on one sequence per dataset. \textit{Loop.} denotes the time of loop detection and loop chunk reconstruction, and \textit{Scale} is the time of chunk alignment. \textit{Opt.} indicates the time of global optimization.}
  \label{tab:supp_cost}
  \small
  \begin{tabular}{l|cccc|cccc|cccc}
    \toprule
    \multirow{2}{*}{Method}
      & \multicolumn{4}{c|}{Hilti~\citep{centanni2026hilti}}
      & \multicolumn{4}{c|}{PanoCity~\citep{guo2026panovggt}}
      & \multicolumn{4}{c}{360Loc~\citep{huang2024360loc}} \\
    \cmidrule(lr){2-5} \cmidrule(lr){6-9} \cmidrule(lr){10-13}
      & Loop.  & Scale  & Opt. & Total
      & Loop.  & Scale  & Opt. & Total
      & Loop.  & Scale  & Opt. & Total \\
    \midrule
    VGGT-Long & \textbf{4.7} & 902.3 & \textbf{0.13} & 1,147.6
    & \textbf{13.4} & 1,671.8 & 0.25 & 2,221.2
    & \textbf{7.4} & 1,197.0 & \textbf{0.03} & 1,578.6\\
    RIGOR  
    & 28.7 & 60.6 & 0.14 & 361.0
    & 110.8 & 109.3 & \textbf{0.18} & 867.5
    & 61.9 & 79.1 & 0.16& 584.3\\
    \rowcolor{orange!20} \method (Ours) 
    & 81.4 & \textbf{0.9} & 1.66 & \textbf{179.3}
    & 63.5 & \textbf{0.9} & 4.10 & \textbf{212.1}
    & 22.9 & \textbf{0.6} & 2.06 & \textbf{133.5} \\    
    \bottomrule
  \end{tabular}
  \end{minipage}  

  \begin{minipage}[t]{\textwidth}
  \vspace{20pt}
  \centering
  \caption{\textbf{Results on additional datasets.} We additionally evaluate on Holo360D, KITTI-360 and Naver.}
  \label{tab:supp_dataset}
  \small
  \begin{tabular}{l|ccc|ccc|ccc}
    \toprule
    \multirow{2}{*}{Method}
      & \multicolumn{3}{c|}{Holo360D~\citep{ou2026holo360d}}
      & \multicolumn{3}{c|}{KITTI-360~\citep{liao2022kitti}}
      & \multicolumn{3}{c}{Naver~\citep{Lee2021IndoorLocDataset}} \\
    \cmidrule(lr){2-4} \cmidrule(lr){5-7} \cmidrule(lr){8-10}
     & ATE (m) & RPE$_r$ ($^\circ$) & RPE$_t$ (m)
       & ATE (m) & RPE$_r$ ($^\circ$) & RPE$_t$ (m)
       & ATE (m) & RPE$_r$ ($^\circ$) & RPE$_t$ (m) \\
    \midrule
    VGGT-Long 
    & 1.970 & 0.780 & 0.206
    & 165.587 & 2.075 & 12.130
    & 4.526 & 1.430 & 0.646\\
    RIGOR  
    & 0.673 & 0.815 & 0.102 
    & 201.882 & 3.145 & 16.494
    &8.912 & 1.434 & 1.219\\
    \rowcolor{orange!20} \method (Ours) 
    & \textbf{0.241} & \textbf{0.497} & \textbf{0.076} 
    & \textbf{84.833} & \textbf{1.503} & \textbf{6.843}
    & \textbf{4.059} & \textbf{0.865} & \textbf{0.565} \\    
    \bottomrule
  \end{tabular}
  \end{minipage}

\end{table*}
\subsection{Point cloud evaluation}
We further evaluate the reconstructed point clouds on PanoCity~\citep{guo2026panovggt} and 360Loc~\citep{huang2024360loc}, which provide ground-truth depth maps and LiDAR depth.
All methods share the same backbone, and we back-project its depth predictions with the predicted camera poses, aligning the resulting point cloud to the ground truth with the $\mathrm{Sim}(3)$ transformation used for the trajectory evaluation.
As shown in Table~\ref{tab:supp_pcd}, \method achieves the best results on all metrics on both datasets, showing that its more accurate trajectories lead to more accurate 3D reconstruction.

\subsection{Pose graph design and loop closure}
We analyze each pose graph design without loops (\textit{No Loop}), with the loop detection of VGGT-Long~\citep{deng2026vggt} (\textit{Generic Loop}), and with our panoramic loop detection (\textit{Panoramic Loop}).
Our design achieves the lowest errors on most metrics in every setting (Table~\ref{tab:supp_graph_loop}).
Moreover, panoramic loop closure consistently reduces ATE and RPE$_t$ compared to generic loop closure for all graph designs, and combining it with our design yields the lowest errors on all metrics.

\subsection{Effect of the number of loops}
We analyze the contribution of each loop detection method by limiting the number of loops.
For each method, we keep the top-$k$ loops per sequence ranked by its detection score (Table~\ref{tab:supp_loop_budget}).
The cyclic detection, which requires all perspective views of two panoramas to match, performs best with only a few loops, as its top-ranked loops are highly reliable.
However, this strict requirement limits the number of loops it can detect, and on Hilti and 360Loc its performance stops improving as it fails to find additional loops.
In contrast, our panoramic detection continues to find valid loops and keeps reducing the error as more loops are used, achieving the lowest ATE on all benchmarks.

\subsection{Runtime analysis}
Table~\ref{tab:supp_cost} decomposes the runtime of VGGT-Long, RIGOR, and \method on one sequence per dataset ($404$, $729$, and $533$ timesteps for Hilti, PanoCity, and 360Loc).
\method aligns the chunks using only the depth ratios of their shared images instead of registering their point maps, reducing chunk alignment (\textit{Scale}), a major bottleneck of the baselines, to a negligible cost.
Our loop detection and global optimization can take longer than those of the baselines, since our pose graph contains edges for every pair of timesteps and every view within each chunk, but this overhead is marginal compared to the time saved in alignment.
As a result, \method requires the shortest total time on all datasets.

\subsection{Additional benchmarks}
We further evaluate \method on additional datasets, Holo360D~\citep{ou2026holo360d}, KITTI-360~\citep{liao2022kitti}, and Naver~\citep{Lee2021IndoorLocDataset}.
For Holo360D, we use the $16$ sequences of the test split, which cover indoor and outdoor scenes.
For KITTI-360, we use its nine sequences and extract six perspective views from the two fisheye cameras.
Naver is captured with six synchronized perspective cameras instead of a panoramic camera, for which we use the calibrated camera rotations as $Q_v$, and we use seven sequences.
As shown in Table~\ref{tab:supp_dataset}, \method achieves the lowest errors on all metrics on all three datasets.
These results show that \method generalizes to other datasets, including a real multi-camera rig.

\subsection{Additional qualitative results}
\begin{figure*}[t]
    \centering
    \includegraphics[width=0.88\linewidth]{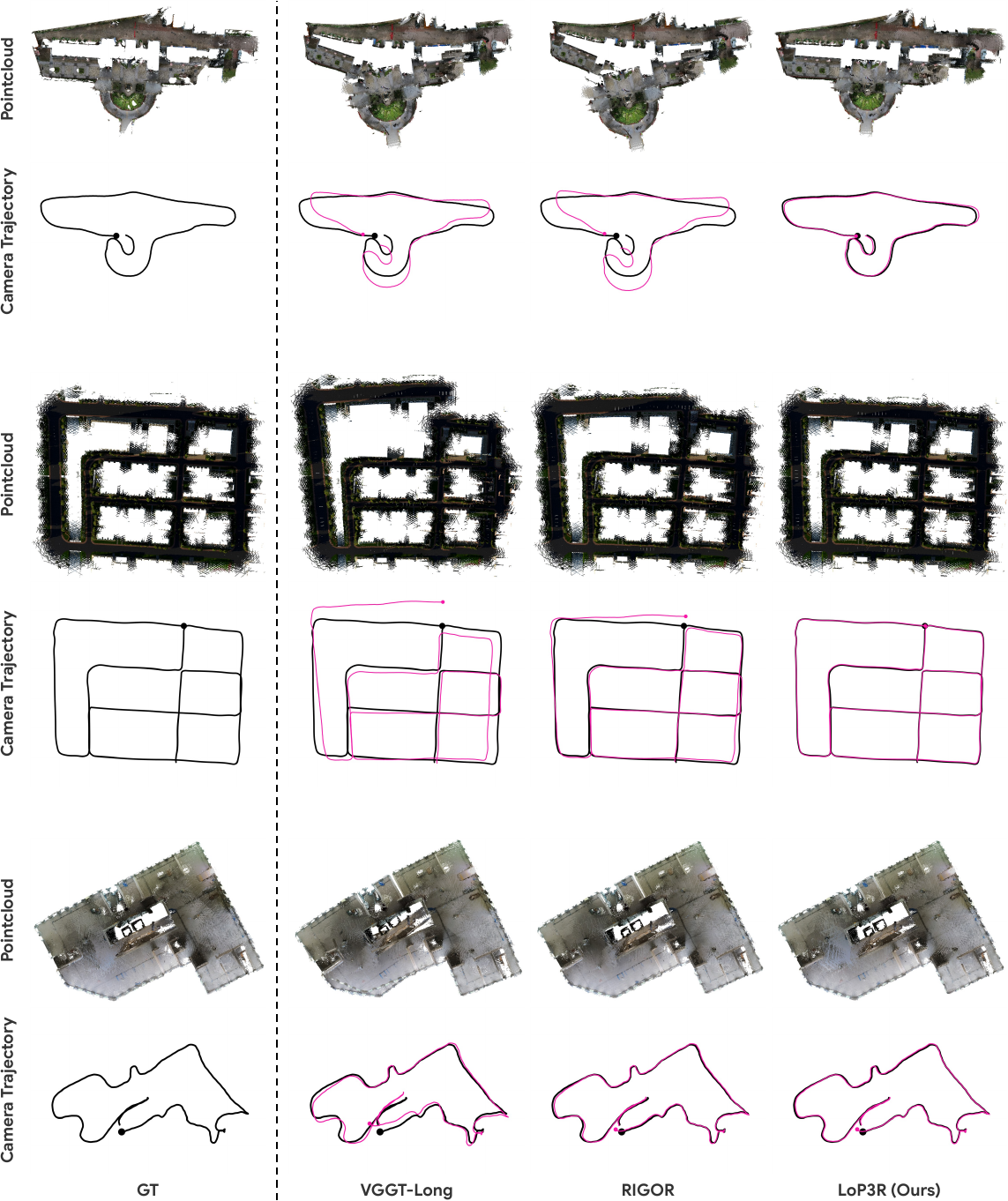}
    \caption{
        \textbf{Additional qualitative comparisons} of \method and baselines against the ground truth. We visualize point clouds and camera trajectories.
    }
    \label{fig:supp_qual_1}
\end{figure*}

\begin{figure*}[t]
    \centering
    \includegraphics[width=0.88\linewidth]{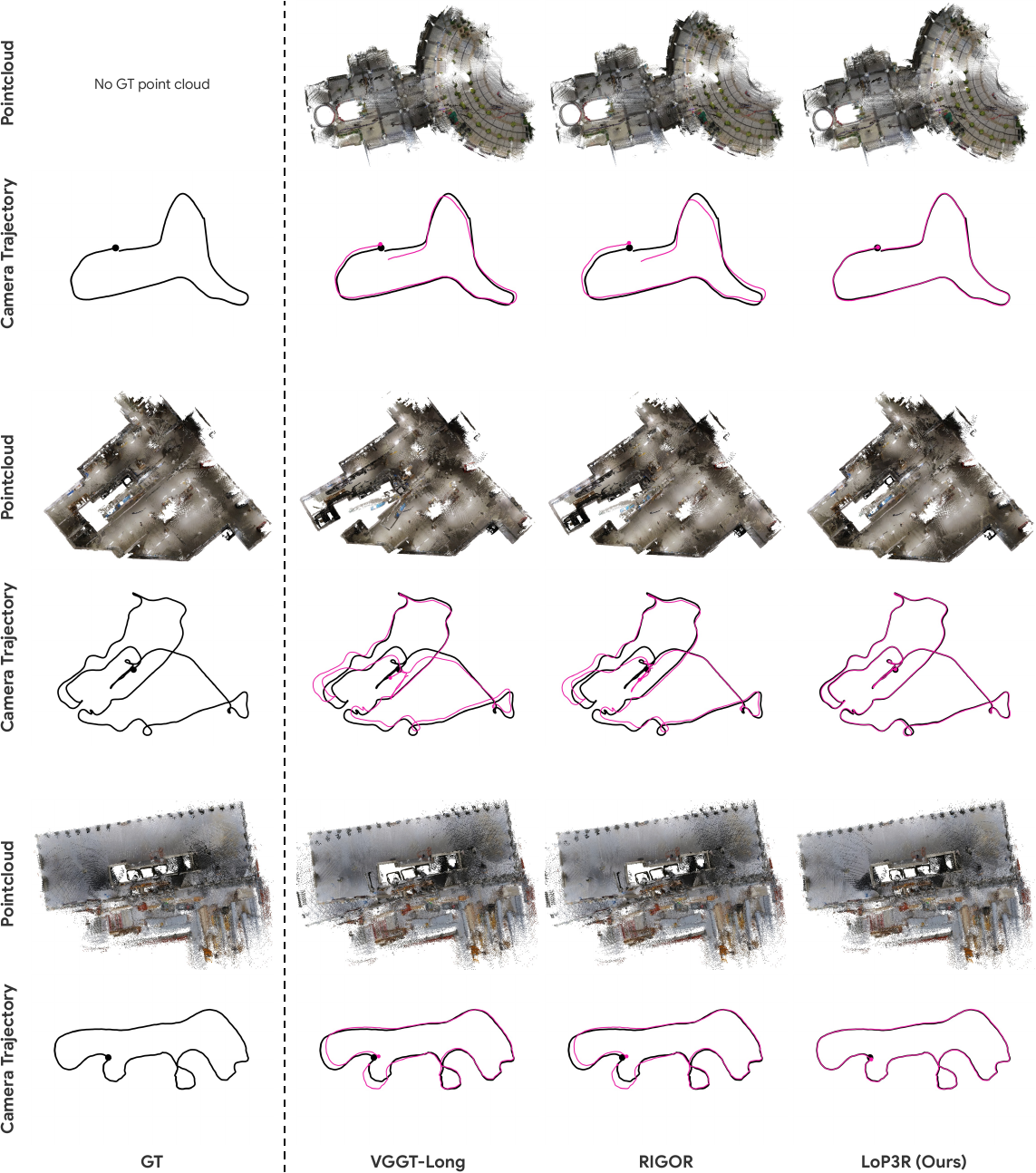}
    \caption{
        \textbf{Additional qualitative comparisons} of \method and baselines against the ground truth. We visualize point clouds and camera trajectories. The 360Loc query sequence in the top row provides no ground-truth geometry.
    }
    \label{fig:supp_qual_2}
\end{figure*}

\begin{figure*}[t]
    \centering
    \includegraphics[width=0.88\linewidth]{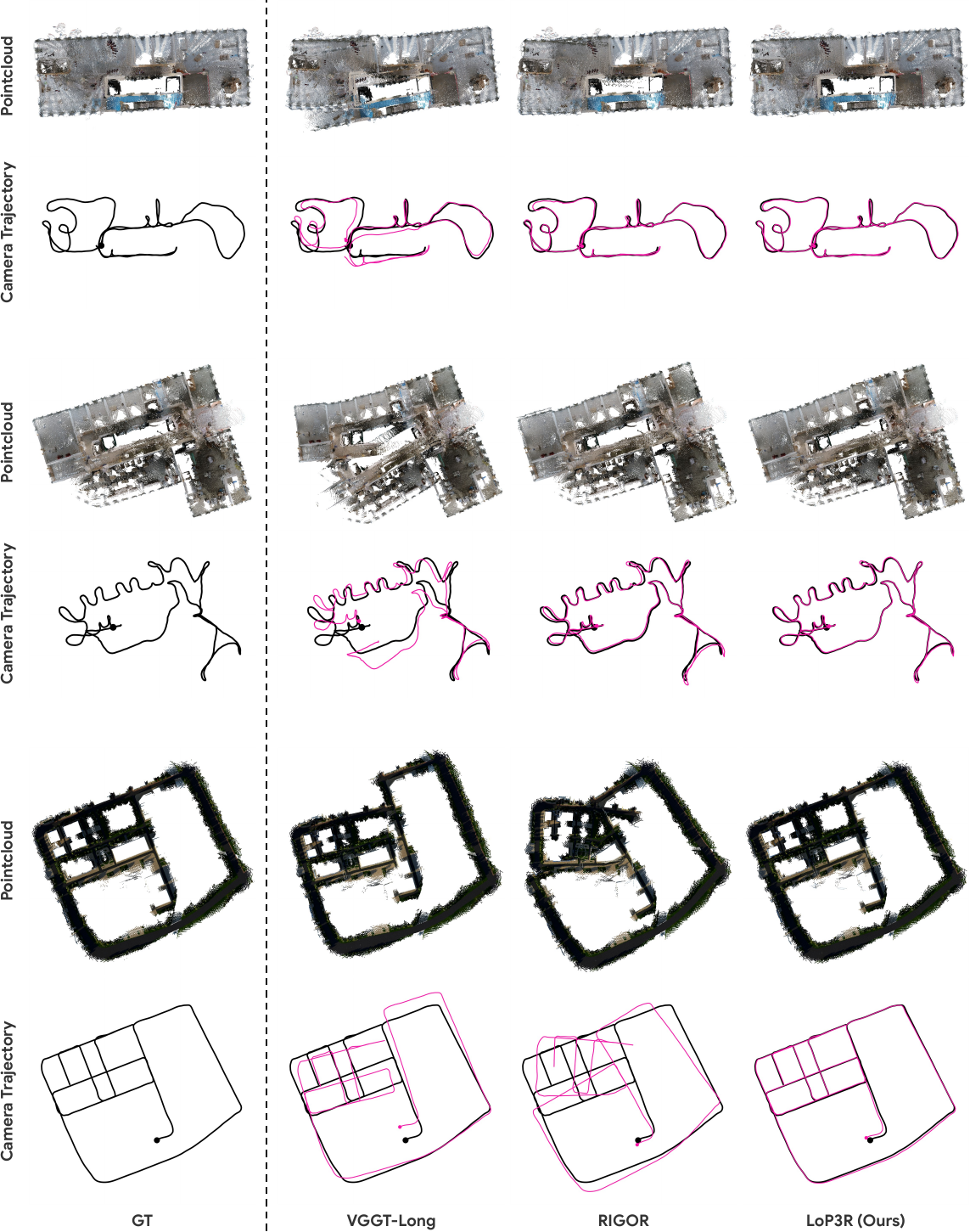}
    \caption{
        \textbf{Additional qualitative comparisons} of \method and baselines against the ground truth. We visualize point clouds and camera trajectories.
    }
    \label{fig:supp_qual_3}
\end{figure*}

\begin{figure*}[t]
    \centering
    \includegraphics[width=0.88\linewidth]{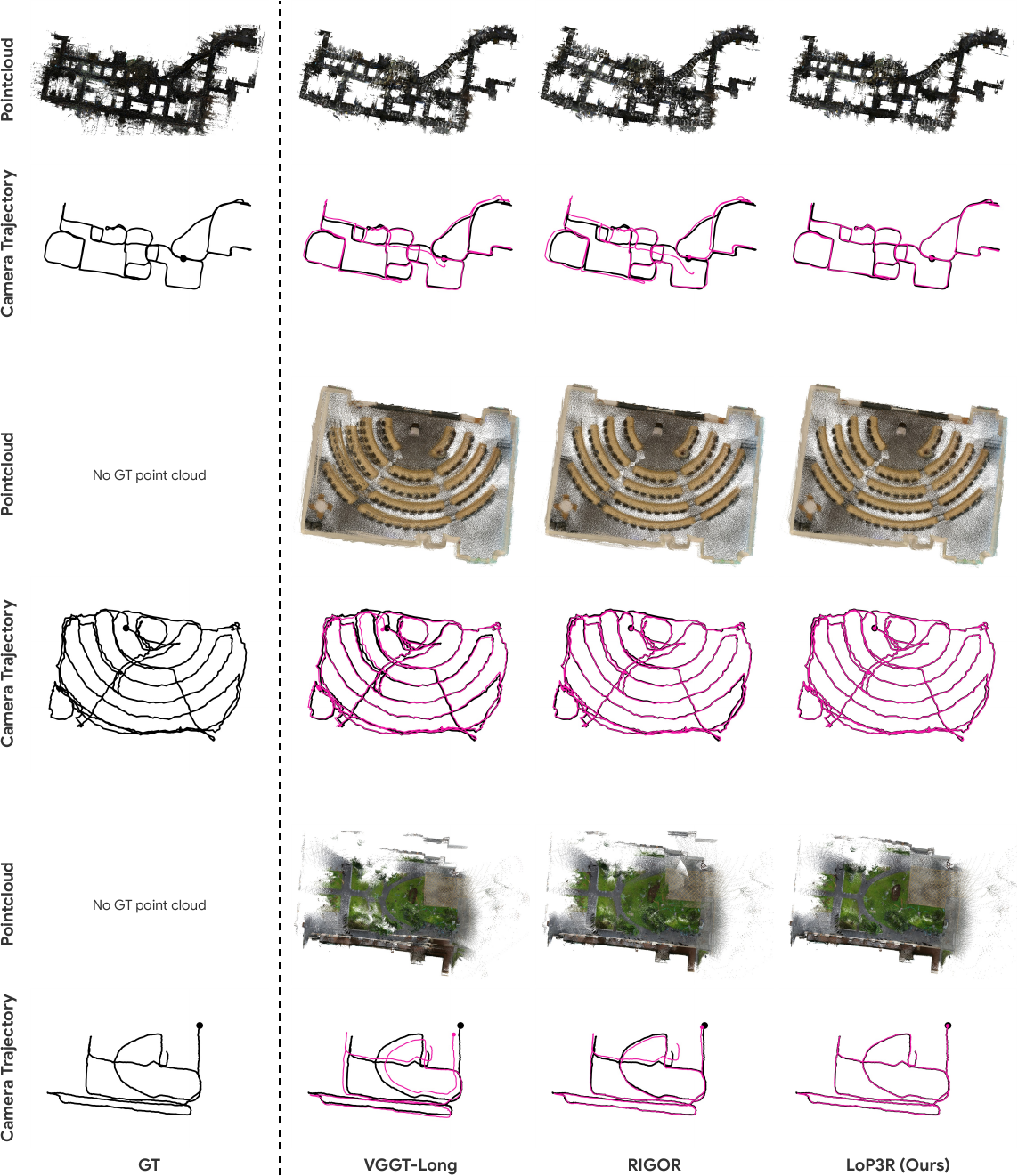}
    \caption{
        \textbf{Additional qualitative comparisons} of \method and baselines against the ground truth. We visualize point clouds and camera trajectories. Holo360D provides no ground-truth geometry.
    }
    \label{fig:supp_qual_4}
\end{figure*}

\begin{figure*}[t]
    \centering
    \includegraphics[width=0.88\linewidth]{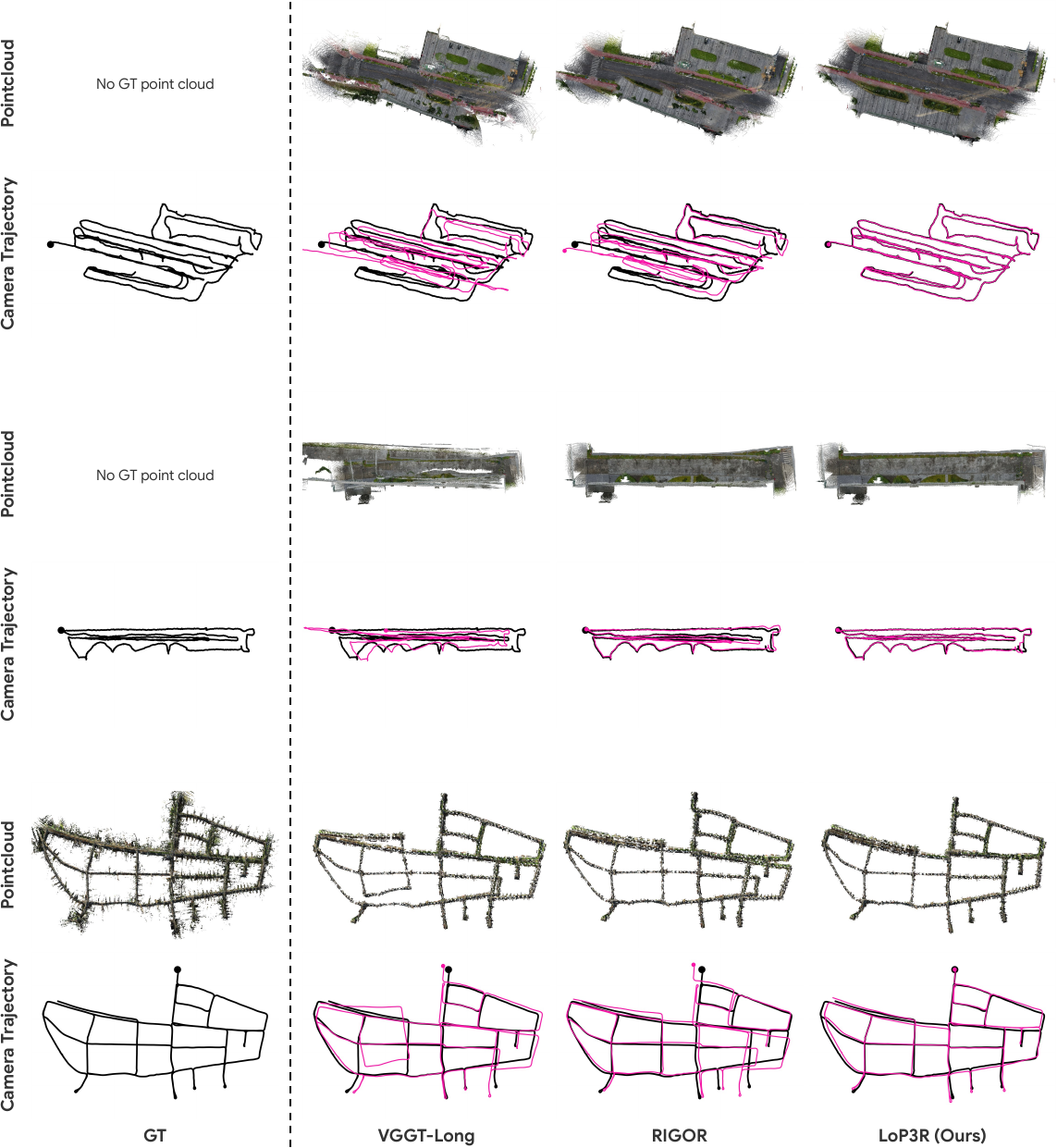}
    \caption{
        \textbf{Additional qualitative comparisons} of \method and baselines against the ground truth. We visualize point clouds and camera trajectories. Holo360D provides no ground-truth geometry.
    }
    \label{fig:supp_qual_5}
\end{figure*}

\crefrange{fig:supp_qual_1}{fig:supp_qual_5} provide additional qualitative comparisons with VGGT-Long and RIGOR on PanoCity, 360Loc, and Hilti, and on the additional benchmarks, Naver, Holo360D, and KITTI-360, with different backbones.
The trajectories estimated by \method closely follow the ground truth, whereas those of VGGT-Long and RIGOR often drift from it as errors accumulate along the sequence, resulting in misaligned and duplicated structures in their point clouds.
For the ground-truth point clouds of the additional benchmarks, we use the LiDAR depth maps provided by Naver and the LiDAR scans of KITTI-360. Holo360D and the 360Loc query sequence in \cref{fig:supp_qual_2} provide no ground-truth geometry.

\end{document}